\documentclass[10pt,twocolumn,letterpaper]{article}

\usepackage[pagenumbers]{cvpr} % arXiv version without review line numbers
\usepackage{cuted} %< for strip environment

\makeatletter
\AtBeginDocument{%
  \@ifpackageloaded{supertabular}{%
    \@ifpackagelater{supertabular}{2025/06/26}{}{%
      \@ifundefined{@startpbox@action}{}{%
        \AddToHook{cmd/x@supertabular/before}{%
          \let\artvla@startpbox@action\@startpbox@action
        }%
        \AddToHook{cmd/x@supertabular/after}{%
          \let\@startpbox@action\@startpbox
        }%
        \AddToHook{cmd/ST@restore/after}{%
          \let\@startpbox@action\artvla@startpbox@action
        }%
      }%
    }%
  }{}%
}
\makeatother

\usepackage{currfile} %< for \currfilebase macro

\usepackage{caption} %< for "\captionof" commands (teaser)
\usepackage{supertabular}
\usepackage{colortbl}
\usepackage{float}
\usepackage{placeins}
\usepackage{pgfplots}
\pgfplotsset{compat=1.18}
\definecolor{cvprblue}{rgb}{0.21,0.49,0.74}
\usepackage[pagebackref,breaklinks,colorlinks,allcolors=cvprblue]{hyperref}

\def\confName{CVPR}
\def\confYear{2027}

\title{Reasoning, Planning, Action: Physical-structured reasoning and dynamic planning for Articulated Object Manipulation Policy Learning}

\author{Yixuan Han$^{1,*}$ \quad Dan Wang$^{1,*}$ \quad Xinrui Cui$^{2,\dagger}$\\
$^{1}$University of Arizona, US \quad
$^{2}$University of North Texas, US\\
$^{*}$Co-first authors \quad $^{\dagger}$Corresponding author
}

\begin{document}
\maketitle
\begin{strip}
\centering
\includegraphics[width=\linewidth,height=240pt,keepaspectratio]{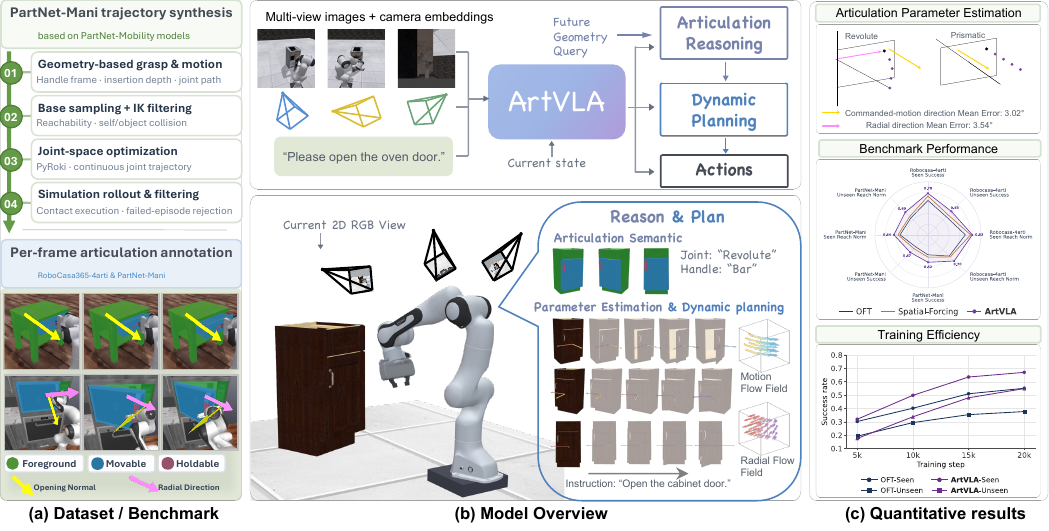}
\captionsetup{hypcap=false}
\captionof{figure}{\textbf{Teaser.} We introduce simulated manipulation demos for articulated objects paired with segmentation and physical parameter annotations, and we report the construction pipeline (left). We propose ArtVLA, which conducts structured articulation reasoning and articulated dynamic planning to learn a manipulation policy (center). Results show the performance of articulation parameter reasoning and action generation of our method (right).}
\captionsetup{hypcap=true}
\label{fig:teaser}
\end{strip}

\makeatletter
\newcommand{\gridbox}[2][\columnwidth]{%
  \vbox{%
    \hsize=#1\relax
    \centering
    #2%
  }%
}
\makeatother

\begin{abstract}
Manipulating articulated objects requires knowing what to manipulate,
how it moves, and further, how it moves over time. Existing Vision-Language-Action
(VLA) policies face challenges in articulated object manipulation due to the lack of physical articulation reasoning. In this work, we introduce ArtVLA, a VLA framework that improves the success rate and robustness of articulated-object manipulation policies. To achieve this, we first conduct Structured Articulation Reasoning to recover part-level location and semantics from 2D observations, and then estimate the articulation parameters
of the movable part. Leveraging this innovation, our Articulated Dynamic Planning queries these
parameters with a sequence of instruction-conditioned future signed joint-angle offsets, producing 
a dynamic geometric flow. Then, we encode the resulting dynamic plan together with observations, language, proprioception, and action tokens in a unified autoregressive Transformer, to learn a manipulation policy. To evaluate generalization across objects, we build
PartNet-Mani, a simulation benchmark generated by an automated pipeline. On the RoboCasa365 articulated subset and PartNet-Mani, ArtVLA raises success by about 14 percentage points over the baseline and shows better training efficiency.
\end{abstract}

\section{Introduction}
\label{sec:intro}
Robotic manipulation for articulated objects requires identifying part positions, inferring articulation parameters, and predicting instruction-conditioned motion. Recently proposed generalist Vision-Language-Action (VLA) models map observations and instructions to robot actions~\cite{rt1,rt2,rtx,octo,openvla,openvla_oft,pi0,pi05,gr00tn1} and have shown remarkable promise. Some approaches that enhance action generation through intermediate reasoning also provide valuable insights: they improve performance through high-level task and scene reasoning~\cite{onetwovla,cotvla}, spatial reasoning~\cite{dreamvla}, or physical reasoning~\cite{flowvla}. However, such embodied reasoning pays limited attention to the instruction-conditioned physical changes of articulated objects. We investigate a pipeline from articulation reasoning to dynamic planning to enable effective articulated object manipulation.

\begin{figure*}[t]
\gridbox[\textwidth]{%
\includegraphics[width=\textwidth]{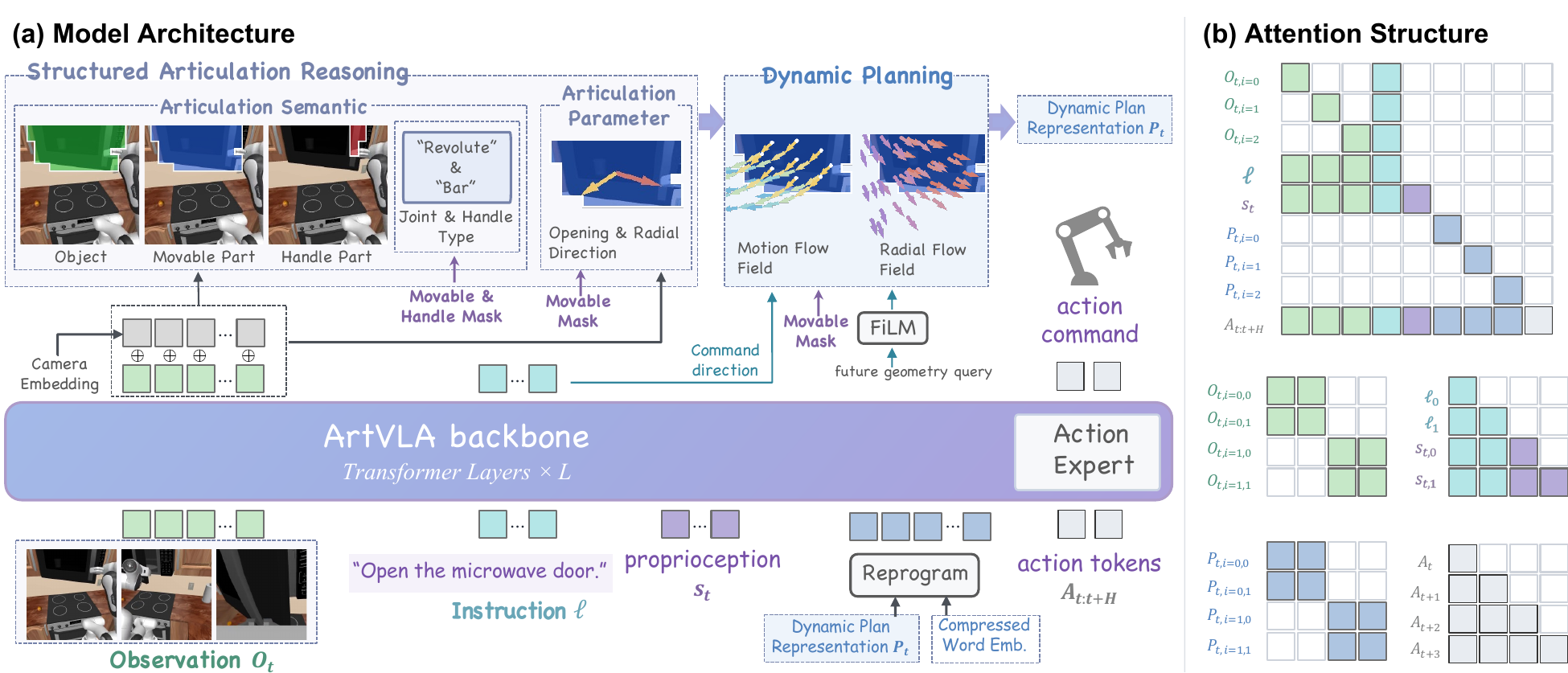}
\caption{\textbf{Model Architecture.} From the observation $O_t$ (three views), proprioceptive state $s_t$, and instruction $\ell$, to determine what to manipulate and how it moves, our method first conducts Structured Articulation Reasoning (\cref{sec:representation}), which predicts three semantic masks $M_{\mathrm{obj}},M_{\mathrm{mov}},M_{\mathrm{hold}}$ and semantic types $y$ (left view displayed), forming $S_t$. In the next step, articulation parameter reasoning gives the directions $o$ and $r$. After that, to see how the movable part moves over time, Articulated Dynamic Planning (\cref{sec:planning}) uses future geometry queries to construct the dynamic geometric flow $F_t$---the motion flow and the radial flow---forming the planning representation $P_t=(S_t,F_t)$, which is injected into the context to condition action generation $A_{t:t+H}$ (\cref{sec:policy}). \Cref{fig:module-dep} shows the detailed module dependency of our method. \textbf{Attention Structure} (\cref{sec:policy}). Overview (top) and details (bottom).}
\label{fig:model_overview}
}
\end{figure*}

Existing embodied reasoning methods enrich VLA policies with geometric and world knowledge, yet leave articulated-part semantics and joint-dependent motion insufficiently represented. They enhance VLA reasoning with geometric, spatial, and dynamic representations~\cite{depthvla,spatialvla,spatialforcing,evo0,dreamvla}. However, such representations offer limited insight into which part to manipulate and how it moves under joint constraints. Inspired by Chain-of-Thought prompting in large language models~\cite{wei2022chain}, which improves reasoning by introducing intermediate steps, we organize articulation understanding into an explicit, structured reasoning process. Our \textbf{Structured Articulation Reasoning} (\cref{sec:representation}) first identifies task-relevant parts and their operational roles through \textbf{Articulation Semantics Reasoning} (\cref{sec:semantics}), then characterizes the identified movable part's joint-constrained motion through \textbf{Articulation Parameter Reasoning} (\cref{sec:arti_estimation}). This process transforms 2D RGB observations into explicit physical knowledge for downstream planning and control.

Some existing methods incorporate future-state prediction into intermediate reasoning to condition action generation~\cite{worldvla,dreamvla,cotvla,flowvla,jepavla,gam}. However, conditioning policies on future frames or their latents may introduce redundant, entangled information for policy learning. Although some methods explicitly predict motion flow as intermediate representations~\cite{flowvla}, they do not specialize motion prediction to the physical constraints of individual articulated parts. Meanwhile, reconstructing articulated 3D assets~\cite{articulateanymesh,videoartgs} or estimating articulation geometry from 3D observations~\cite{eisner2022flowbot3d,flowbotpp} can limit real-time applicability. We address these gaps with \textbf{Articulated Dynamic Planning} (\cref{sec:planning}). Building on the estimated articulation parameters, our method queries articulation geometry over future signed joint-angle offsets according to the language instruction. The resulting dynamic geometric flow represents the positions of the movable parts and how they move over time, bridging 2D RGB observations and action learning.

Building on these components, we propose \textbf{ArtVLA}, a unified VLA framework that integrates structured articulation reasoning and articulated dynamic planning into manipulation policy learning. ArtVLA represents the predicted articulation semantics, physical parameters, and future dynamic geometry as an explicit intermediate articulation plan. To make this plan accessible to the action policy, we adopt reprogramming cross-attention~\cite{timellm} and encode it into a representation space shared with the autoregressive transformer backbone. This unified structure allows the reasoned information to effectively condition action generation.

Our contributions are threefold:
\begin{itemize}
    \item We introduce an articulation-centric paradigm for articulated object manipulation, combining Structured Articulation Reasoning and Articulated Dynamic Planning to derive instruction-conditioned motion plans.

    \item We propose ArtVLA, a unified VLA framework that encodes articulation semantics, physical parameters, and dynamic geometry into a per-visual-token articulation plan and uses this plan to condition action generation. Experiments demonstrate its effectiveness in articulation parameter prediction and action generation.

    \item To support the evaluation of generalization across articulated objects, we construct PartNet-Mani, a simulation benchmark comprising 30 PartNet-Mobility objects~\cite{partnetmobility} with diverse joint and handle configurations. We also detail our automated simulation-based data generation pipeline.
\end{itemize}
\section{Related Work}
\label{sec:related}
\subsection{Vision-Language-Action Models}
Vision-language-action (VLA) models have shown potential in leveraging pretrained vision-language models and learning manipulation policies from large-scale robot demonstrations~\cite{rt1,rt2,openvla,pi0}. RT-1~\cite{rt1}, RT-2~\cite{rt2} and OpenVLA~\cite{openvla} formulate robot control as sequence modeling over discretized action tokens. Meanwhile, $\pi_0$~\cite{pi0} and GR00T N1~\cite{gr00tn1} adopt flow-matching-based action generation for continuous control. Despite their strong generalization, these models learn direct mappings from observations to actions, leaving task-relevant properties to be captured implicitly in latent representations. For articulated object manipulation, such properties include the semantics of object parts and how their joints govern motion. Our proposed ArtVLA makes these properties explicit through structured articulation reasoning and intermediate dynamic planning, providing effective physical conditions for policy learning.

\subsection{Embodied Reasoning for Robotics}
To move beyond direct observation-to-action mappings, recent work introduces intermediate reasoning into VLA models. Language-based approaches~\cite{ecot,thinkact} generate textual or latent plans to guide action generation. Spatial and geometric reasoning methods incorporate geometric cues into policy learning, including generating depth maps~\cite{molmoact}, leveraging the supervision of 3D geometric pretrained models~\cite{spatialforcing,depthvla}, or reconstructing a 3D point cloud as reasoning~\cite{dexart}. Another line of work introduces predictive reasoning: some work jointly models actions and future visual, semantic, and geometric world knowledge~\cite{worldvla,dreamvla,cotvla,gam}; others introduce optical flow as an intermediate representation of motion~\cite{flowvla,dream2flow}. While existing approaches enhance VLA reasoning with semantic, spatial, or predictive information, they lack explicit articulation-specific physical reasoning. ArtVLA addresses this gap through articulation semantics reasoning and articulation parameter reasoning.

\subsection{Articulated Object Modeling and Manipulation}
Existing work on articulated objects spans reconstruction, modeling, and manipulation. On the reconstruction side, they recover rich geometric structures from images, meshes, and videos, primarily for object modeling and simulation~\cite{urdformer,physxanything,articulateanymesh,videoartgs,part2gs}. On the manipulation side, FlowBot++, FlowBot3D, ArticuBot~\cite{eisner2022flowbot3d,flowbotpp,articubot}, and others~\cite{momasg,dream2flow,forcetwin,vitacman} predict per-point motion flows or grasp cues from 3D observations for robot manipulation, while ArtiBrain~\cite{artibench} couples Vision-Language sub-goal reasoning with affordance-guided control. Despite these advances, they do not jointly model articulation semantics and physical properties from 2D observations or learn a manipulation policy. To address this gap, ArtVLA derives instruction-conditioned dynamic plans from structured articulation reasoning on 2D observations and injects them into the action policy for generalizable manipulation.

\section{Method}
\label{sec:method}

\subsection{Problem Formulation}
\label{sec:problem}

\begin{figure}[t]
\gridbox{%
\includegraphics[width=\linewidth]{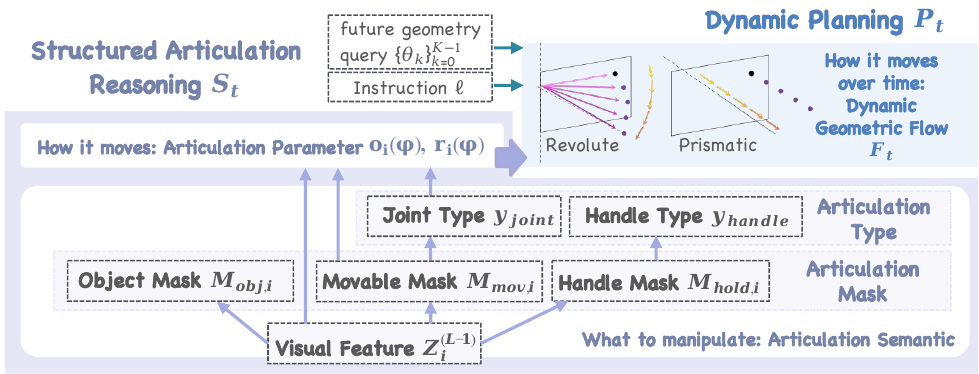}
\caption{Detailed module dependency of our articulation reasoning and dynamic planning.}
\label{fig:module-dep}
}
\end{figure}

At time $t$, given the multi-view observation $O_t$, the language instruction $\ell$, and the proprioceptive state ${s}_t$, the policy $p_\theta$ predicts the action chunk ${A}_{t:t+H}$ for the next $H$ steps. Instead of conditioning the action directly on perception, we introduce an intermediate articulation plan $P_t=(S_t,F_t)$, comprising a structured articulation representation $S_t$ and a dynamic geometric flow $F_t$, and the action distribution marginalizes over the plan:
\begin{flalign}
&\begin{aligned}
    p_\theta({A}_{t:t+H} \mid O_t, \ell, {s}_t)
    &= \int p_\theta(P_t \mid O_t, \ell) \\
    &\quad \cdot p_\theta({A}_{t:t+H} \mid O_t, \ell, {s}_t, P_t)\, dP_t,
\end{aligned}&
    \label{eq:factor}
\end{flalign}
Our policy uses an $L$-layer Transformer~\cite{transformer} to jointly encode observation, instruction, state, plan, and action tokens.

\subsection{Structured Articulation Reasoning}
\label{sec:representation}
The structured component of the articulation plan $P_t$, denoted by $S_t$, answers two complementary questions about the observed scene: \emph{what is being manipulated}, and \emph{how it moves} when the joint is actuated. We therefore factor $S_t$ into two structures, the articulation semantics and the geometric articulation parameters, predicted in sequence:
\begin{flalign}
&p_\theta(S_t \mid O_t,\ell)
= p_\theta(M_t,y \mid O_t,\ell)
\cdot p_\theta(o,r \mid M_t,y,O_t,\ell)&
\label{eq:s-factor}
\end{flalign}
where $M_t$ denotes the articulation masks and $y$ the discrete articulation types, namely the joint and handle types. This factorization first identifies the articulation semantics of the relevant parts in \cref{sec:semantics} and then estimates articulation parameters in \cref{sec:arti_estimation}. The definitions of Opening Direction $o$ and Radial Direction $r$ are detailed in \cref{sec:arti_estimation}.

\subsubsection{What to manipulate: Articulation Semantics Reasoning}
\label{sec:semantics}
\textbf{Geometry-aware visual features.}
To inject multi-view geometric information into visual features, we construct a Pl\"ucker camera embedding~\cite{plucker_lfn} for each visual token at the last Transformer layer $L-1$. Given the camera intrinsics and extrinsics of view $i$, we average and normalize the pixel rays within each patch to obtain the ray direction ${d}_i$, while the camera center ${c}_i$ is shared across tokens in the same view. The resulting six-dimensional camera embedding is
\begin{equation}
{U}_i =
[{d}_i; {c}_i\times{d}_i]
\in \mathbb{R}^{N_i\times 6}.
\end{equation}
We project the embeddings to the visual feature dimension using a zero-initialized linear layer and update the visual features as
\begin{flalign}
&{Z}_i^{(L-1)}
\leftarrow
{Z}_i^{(L-1)} + {U}_i {W}_{\mathrm{camera}},
\quad
{Z}_i^{(L-1)}\in\mathbb{R}^{N_i\times D},&
\label{eq:plucker}
\end{flalign}
where ${Z}_i^{(L-1)}$ denotes the visual features of view $i$ and $D$ is the Transformer hidden dimension.

\textbf{Semantic Part Segmentation.}
We formulate part segmentation as per-token classification. A linear projection followed by sigmoid activation maps each visual token to three independent mask channels:
\begin{equation}
\begin{aligned}
\hat{{M}}_{i}
&=
[\hat{{M}}_{\mathrm{obj},i};
\hat{{M}}_{\mathrm{mov},i};
\hat{{M}}_{\mathrm{hold},i}]\\
&=
\operatorname{Sigmoid}\!\left({Z}_i^{(L-1)}{W}_{\mathrm{mask}}\right),
\quad
\hat{{M}}_i\in\mathbb{R}^{N_i\times 3}.
\end{aligned}
\label{eq:mask-pred}
\end{equation}
The three channels correspond to object, movable-part, and holdable-part masks, respectively. We supervise the three channels using weighted binary cross-entropy:
\begin{equation}
\begin{aligned}
\mathcal{L}_{\mathrm{mask}}
=
\frac{1}{|\mathcal{V}|}
\sum_{i\in\mathcal{V}}
\sum_k w_k
\operatorname{BCE}(\hat{{M}}_{k,i},{M}_{k,i}^*),
\end{aligned}
\label{eq:mask}
\end{equation}
where ${M}_{k,i}^*$ denotes the ground-truth mask for channel $k$ in view $i$, and $(w_{\mathrm{obj}},w_{\mathrm{mov}},w_{\mathrm{hold}})=(1,5,20)$ balances the contributions of channels with different spatial coverage. The BCE is computed over visual tokens within each view and averaged across views.

\textbf{Joint and Handle Type.}
We predict object-level joint and handle types by mean-pooling movable-part and holdable-region features, respectively:
\begin{equation}
\hat{y}_k =
\operatorname{Pool}
\left(
Z^{(L-1)}\odot\operatorname{sg}(M_k)
\right)W_k,
\quad
k\in\{\mathrm{joint},\mathrm{handle}\},
\label{eq:type}
\end{equation}
where $M_{\mathrm{joint}}=M_{\mathrm{mov}}$ and $M_{\mathrm{handle}}=M_{\mathrm{hold}}$. The predictions have $C_{\mathrm{joint}}$ and $C_{\mathrm{handle}}$ classes, respectively. The two classification losses are combined as
\begin{equation}
\mathcal{L}_{\mathrm{sem}}
=
\sum_{k\in\{\mathrm{joint},\mathrm{handle}\}}
\mathcal{L}_{\mathrm{CE}}(\hat{y}_k,y_k^*).
\label{eq:semantic_loss}
\end{equation}
Here, $\operatorname{sg}(\cdot)$ denotes stop-gradient, following the segmentation head's mask protocol.

\subsubsection{How it moves: Articulation Parameter Reasoning}
\label{sec:arti_estimation}

We represent the Opening Direction $o$ and Radial Direction $r$ as per-token unit direction fields over the movable part. Their geometric definitions depend on the underlying joint type. For a revolute joint, let $h$ denote the unit hinge axis, oriented such that positive rotation corresponds to opening, and let $b$ be a point on the axis. A material point $x(0)$ on the movable part rotates around the hinge axis with angular offset $\varphi$:
\begin{equation}
\begin{aligned}
Q_h(\varphi)
&=
I+\sin\varphi\,[h]_{\times}
+(1-\cos\varphi)[h]_{\times}^{2},\\
x(\varphi)
&=
b+Q_h(\varphi)(x(0)-b),
\end{aligned}
\label{eq:revolute-motion}
\end{equation}
where $[h]_{\times}v=h\times v$. The Radial Direction rotates with the movable part:
\begin{equation}
r(\varphi)=Q_h(\varphi)r(0).
\label{eq:radial-rot}
\end{equation}
Differentiating the point position with respect to $\varphi$ gives
\begin{equation}
\frac{\partial x(\varphi)}{\partial\varphi}
=
h\times Q_h(\varphi)(x(0)-b)
=
\rho\,h\times r(\varphi),
\label{eq:tangential-motion}
\end{equation}
where $\rho$ is the point's perpendicular distance to the hinge axis. Accordingly, the Opening Direction is defined as the unit tangent along the positive rotational motion:
\begin{equation}
o(\varphi)=h\times r(\varphi),
\label{eq:opening-revolute}
\end{equation}
where $o(0)$ is the opening-oriented panel-normal annotation attached to the moving link.

For a prismatic joint, the movable part translates along a fixed axis without rotating. Its Opening Direction $o$ corresponds to the positive translation direction:
\begin{equation}
x(\delta)=x(0)+\delta o,
\qquad
\frac{\partial x(\delta)}{\partial\delta}=o,
\label{eq:prismatic-motion}
\end{equation}
where $\delta$ is the signed displacement. The Opening Direction remains constant across configurations, and no Radial Direction is defined.

Although revolute and prismatic joints are parameterized by angular and linear displacements, respectively, we use a unified angular-offset query $\varphi$ for direction prediction. For revolute joints, $\varphi$ represents the angular displacement, while for prismatic joints, we query only the zero-offset configuration, whose Opening Direction corresponds to the positive translation direction. We encode the query using a multi-frequency trigonometric embedding:
\begin{equation}
c(\varphi)=
[
\cos\tfrac{\varphi}{2},
\sin\tfrac{\varphi}{2},
\cos\varphi,
\sin\varphi,
\cos2\varphi,
\sin2\varphi
].
\label{eq:trig}
\end{equation}
We condition visual features on this embedding using feature-wise linear modulation (FiLM)~\cite{film}. For $v\in\{o,r\}$, the prediction head is
\begin{align}
f^v_i
&=Z_i^{(L-1)}W^v_{\mathrm{in}},\nonumber\\
u^v_i(\varphi)
&=W^v_{\mathrm{out}}\operatorname{ReLU}
\left(
\operatorname{FiLM}(f^v_i,c(\varphi))
\right),\nonumber\\
\hat v_i(\varphi)
&=\operatorname{L2Norm}
\left(
\operatorname{sg}(M_{\mathrm{mov},i})
\odot u^v_i(\varphi)
\right).
\label{eq:direction-head}
\end{align}
The two heads have independent learnable parameters, with the Radial Direction head used only for revolute links. The movable-part mask follows the same ground-truth training and predicted-mask inference protocol as the semantic segmentation head (\cref{sec:semantics}). Here, $\operatorname{sg}(\cdot)$ denotes stop-gradient, as in \cref{eq:type}.

We supervise the predicted direction fields using a multi-view cosine loss:
\begin{equation}
    \begin{aligned}
\mathcal{L}_{\mathrm{geo}}(\varphi)
&=
\frac{1}{|\mathcal{V}|}
\sum_{i\in\mathcal{V}}
\Bigg[
\frac{1}{|\mathcal{I}_i^o|}
\sum_{j\in\mathcal{I}_i^o}
\bigl(1-\hat{o}_{i,j}(\varphi)^\top o^*_{i,j}(\varphi)\bigr)\\
&\quad
+\mathbb{1}_{\mathrm{rev}}
\frac{1}{|\mathcal{I}_i^r|}
\sum_{j\in\mathcal{I}_i^r}
\bigl(1-\hat{r}_{i,j}(\varphi)^\top r^*_{i,j}(\varphi)\bigr)
\Bigg].
\end{aligned}
\label{eq:geo-loss}
\end{equation}
where $\mathcal{I}_i^o$ and $\mathcal{I}_i^r$ denote the valid tokens for Opening Direction and Radial Direction supervision, respectively, and $\mathbb{1}_{\mathrm{rev}}$ indicates whether the joint is revolute.

\subsection{Articulated Dynamic Planning}
\label{sec:planning}

Given the structured articulation representation $S_t$ and the estimated direction fields, we construct an instruction-conditioned articulation plan:
\begin{equation}
P_t=(S_t,F_t),
\label{eq:flow-factor}
\end{equation}
where $F_t$ encodes the Commanded Motion Directions at the queried configurations.

\textbf{How it moves over time: Dynamic Geometric Flow Construction.}
We predict the commanded motion sign $\sigma\in\{+1,-1\}$ from the language instruction using a binary classification head, where $+1$ and $-1$ denote opening and closing, respectively.

For revolute joints, we define a sequence of non-negative angular offsets for future geometry queries, $\{\theta_k\}_{k=0}^{K-1}$, with $\theta_0=0$ and $\theta_k>0$ for $k\geq1$. The corresponding signed angular offsets are
\begin{equation}
\varphi_k=\sigma\theta_k.
\label{eq:signed-offset}
\end{equation}
We use these offsets to query the estimated direction fields:
\begin{equation}
\begin{aligned}
m_k &= \sigma o(\varphi_k),\\
r_k &= r(\varphi_k),
\qquad k=0,\ldots,K-1,
\end{aligned}
\label{eq:query}
\end{equation}
where $m_k$ denotes the Commanded Motion Direction, obtained by orienting the Opening Direction according to the commanded motion sign. During training, the ground-truth sign $\sigma^*$ determines the query offsets, whereas the predicted sign $\hat{\sigma}$ is used at inference.

For prismatic joints, we directly obtain the Commanded Motion Direction from the zero-offset Opening Direction:
\begin{equation}
m_0=\sigma o(0).
\label{eq:prismatic-flow}
\end{equation}
The resulting dynamic geometric flow is
\begin{equation}
F_t=
\begin{cases}
\{(m_k,r_k)\}_{k=0}^{K-1}, & \text{revolute},\\
\{(m_0,\mathbf{0})\}, & \text{prismatic}.
\end{cases}
\label{eq:flow}
\end{equation}

We supervise the queried geometric fields and the language-conditioned motion classification using
\begin{equation}
\mathcal{L}_{\mathrm{flow}}
=
\frac{1}{|\mathcal{K}|}
\sum_{k\in\mathcal{K}}
\mathcal{L}_{\mathrm{geo}}(\varphi_k)
+
\lambda_{\sigma}
\mathcal{L}_{\mathrm{CE}}(\hat{\sigma},\sigma^*),
\label{eq:dynamic-loss}
\end{equation}
where $\mathcal{K}=\{0,\ldots,K-1\}$ for revolute joints and $\mathcal{K}=\{0\}$ for prismatic joints.

\textbf{Dynamic Plan Representation.}
We represent the articulation plan as $P_t=(S_t,F_t)$, combining per-token articulation semantics with instruction-conditioned geometric flow. All predicted directions are first transformed into the world coordinate frame using the camera-to-world rotation $R_i$. For token $j$ in view $i$, the semantic representation concatenates the three segmentation channels with the object-level handle and joint type predictions gated by their corresponding masks:
\begin{equation}
s_{i,j}=
\big[
M_{i,j};
y_{\mathrm{handle}}\odot M_{\mathrm{hold},i,j};
y_{\mathrm{joint}}\odot M_{\mathrm{mov},i,j}
\big].
\label{eq:struct-vec}
\end{equation}

In our main model, we attach the geometric flow to each visual token by concatenating its queried motion and radial directions:
\begin{equation}
p_{i,j}=
\big[
s_{i,j};
\{R_i m_{i,j,k}\}_{k=0}^{K-1};
\{R_i r_{i,j,k}\}_{k=0}^{K-1}
\big],
\label{eq:scatter-vec}
\end{equation}
where the radial components are zero for prismatic joints. This token-level representation preserves the visual layout and has a feature dimension of $3+C_{\mathrm{handle}}+C_{\mathrm{joint}}+6K$. We compare it against an object-level representation that aggregates the geometric flow into one motion vector per query in \cref{sec:exp-ablation}.

\subsection{Manipulation Policy Learning}
\label{sec:policy}

\textbf{Policy Architecture.}
Our policy follows OpenVLA-OFT~\cite{openvla_oft}, using Qwen2.5-VL-3B~\cite{qwen25vl} as the vision-language backbone. It takes multi-view observations, language instructions, and proprioceptive states as input, and predicts a chunk of $H$ future actions in parallel. An MLP action head maps the corresponding Transformer hidden states to continuous normalized end-effector actions.

\textbf{Plan Injection.}
We map the per-token plan vectors $P_t=\{p_{i,j}\}$ from \cref{eq:scatter-vec} into the backbone embedding space using reprogramming cross-attention~\cite{timellm}. The plan vectors serve as queries, while the word-embedding table is compressed along the vocabulary dimension into 64 key-value vectors:
\begin{equation}
\begin{aligned}
E' &= W_{\mathrm{c}}E
\in\mathbb{R}^{64\times D},\\
P_t &\leftarrow
\operatorname{Attn}
\left(
P_t W_q,E'W_k,E'W_v
\right)W_o,
\end{aligned}
\label{eq:reprogram}
\end{equation}
where $E\in\mathbb{R}^{|\mathcal{V}_{\mathrm{vocab}}|\times D}$ denotes the word-embedding table. As shown in \cref{fig:model_overview}(b), the mapped plan tokens are inserted between the state and the action query tokens.

\textbf{3D RoPE and Attention Structure.}
We use 3D RoPE~\cite{qwen25vl} for temporal and spatial position encoding. Observation, instruction, state, and plan tokens use time index $0$, while action queries use indices $0,\ldots,H-1$; text tokens follow diagonal spatial positions, and visual and plan tokens retain their two-dimensional grid coordinates.

As illustrated in \cref{fig:model_overview}(b), observation tokens $O_t$ and plan tokens $P_t$ attend bidirectionally within each view, with cross-view attention blocked. Instruction $\ell$, state $s_t$, and action tokens $A$ follow causal attention.

\textbf{Action Prediction Objective.}
We optimize continuous action prediction using an L1 regression loss:
\begin{equation}
\mathcal{L}_{\mathrm{action}}
=
\frac{1}{H}
\sum_{\tau=t}^{t+H-1}
\left\|
\hat{A}_{\tau}-A_{\tau}
\right\|_1.
\label{eq:l1}
\end{equation}

\subsection{Training and Inference}
\label{sec:training}

We jointly optimize the articulation prediction and manipulation policy objectives. The plan loss combines part segmentation, articulation semantics, and geometric flow construction:
\begin{equation}
\begin{aligned}
\mathcal{L}_{\mathrm{plan}}
&=
\mathcal{L}_{\mathrm{mask}}
+
\mathcal{L}_{\mathrm{sem}}
+
\mathcal{L}_{\mathrm{flow}},\\
\mathcal{L}_{\mathrm{total}}
&=
\mathcal{L}_{\mathrm{action}}
+
\lambda\mathcal{L}_{\mathrm{plan}},
\qquad \lambda=0.5.
\end{aligned}
\label{eq:total}
\end{equation}
At inference, the policy operates in two passes: it first predicts the dynamic plan $P_t$, then injects it into the policy context to predict the action chunk.

\section{Dataset}
\label{sec:dataset}

We curate and annotate two manipulation datasets, as illustrated in \cref{fig:teaser}(a). They are described below.

\subsection{RoboCasa365-4arti}
\label{sec:data-robocasa}

We select four RoboCasa365~\cite{robocasa365} tasks involving opening and closing a microwave, oven door, toaster-oven door, and fridge drawer. Each task contains 100 episodes (50 opening and 50 closing), with one single-DoF articulated object per episode and an average length of 174 frames (8.7\,s). Scenes vary in kitchen layout, object appearance, and background.

The robot is a 7-DoF Panda arm on a fixed-height mobile base with negligible planar displacement. We use left, right, and wrist cameras at 20\,Hz. The evaluation set contains a Layout-OOD subset with no layout overlap with training and a Style-OOD subset with no style overlap with training.

\subsection{PartNet-Mani}
\label{sec:data-pyroki}

We construct an additional benchmark from PartNet-Mobility~\cite{partnetmobility} to increase articulated-object diversity, covering storage furniture, tables, and trash cans with revolute and prismatic joints and bar or knob handles. The dataset includes both opening and closing demonstrations, with no overlap in object or background appearance between the seen training and unseen evaluation sets. We use a fixed-base 7-DoF Panda and the same three camera views as RoboCasa365-4arti, following the LIBERO/RoboCasa configuration~\cite{libero,robocasa}. All recordings are at 20\,Hz. \Cref{tab:data-stats} summarizes both datasets.

\begin{table}[t]
\centering
\caption{Episode length. Means are rounded to the nearest frame.}
\label{tab:data-stats}
\resizebox{\columnwidth}{!}{%
\begin{tabular}{lrrrr}
\toprule
Collection & Categories & Objects & Total frames & Mean frames \\
\midrule
RoboCasa365-4arti & 4 & 50 & 69798 & 174 \\
PartNet-Mani & 3 & 30 & 144719 & 236 \\
\bottomrule
\end{tabular}}
\end{table}

\begin{figure}[t]
\gridbox{%
\includegraphics[width=\linewidth]{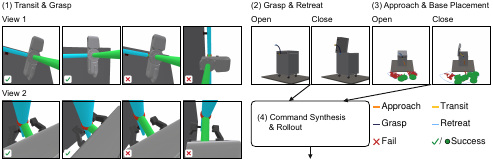}
\caption{PartNet-Mani generation on a revolute lid. We show retention and discarding at each stage.}
\label{fig:partnet-pipeline}
}
\end{figure}

PartNet-Mani episodes are generated by an automated pipeline built on PyRoki~\cite{pyroki} planning and MuJoCo~\cite{mujoco} replay (\cref{fig:partnet-pipeline}). Each episode has four stages: \textit{Approach}, \textit{Transit}, \textit{Grasp}, and \textit{Retreat}. Full details are provided in Appendix~\Cref{app:dataset}.

\textbf{Transit and grasp orientation.}
We sample grasp poses around the handle axis and the panel normal, varying both gripper orientations and insertion depths ($0$ to $40$\,mm). Poses containing collisions or failed grasps (i.e., closed fingers missing the handle) are discarded.

\textbf{Grasp and retreat.}
Each kept pose is welded to the movable link and carried along the known link motion, followed by a $0.05$--$0.10$\,m retreat. This gives one end-effector path per pose, with no filtering.

\textbf{Approach and base placement.}
For each path, we sample base placements on a ring around the handle and noisy initial arm configurations, prepend an approach segment, and solve IK at every waypoint. Paths with a waypoint that has no IK solution, or with self- or object collisions, are discarded.

\textbf{Joint-space optimization.}
Each retained path is optimized as a whole in joint space using PyRoki~\cite{pyroki}, with the end-effector pose enforced as a hard constraint during the grasp phase. This converts pointwise IK solutions into a continuous joint trajectory.

\textbf{Command synthesis and rollout.}
Trajectories are converted into 20\,Hz commands and replayed. Episodes with stalled end effectors or insufficient object motion are discarded.

\section{Experiments}
\label{sec:experiments}

\subsection{Experimental Setup}
\label{sec:exp-setup}
\enlargethispage{1.5\baselineskip}
Our proposed method uses LoRA (fixed rank $32$) fine-tuning with an OFT-style training strategy~\cite{openvla_oft}. We train ArtVLA with different backbones for fair comparisons. OFT omits articulation reasoning, and Spatial Forcing~\cite{spatialforcing} builds on OFT. During Dynamic Planning, we set angular magnitudes $\theta_k\in\{0^\circ,5^\circ,10^\circ,15^\circ,20^\circ\}$. During evaluation, we randomize the initial joint configuration of the arm (with variance $0.02$) to verify the model's robustness to robot state. We report the mean value of three randomization seeds for each table cell. Our implementation follows the StarVLA codebase~\cite{starvla}.

\textbf{Optimization.}
Three groups of trainable parameters share a learning rate of $1\times 10^{-4}$---the LoRA adapters, the MLP action head, and the remaining parameters trained for the target $\mathcal{L}_{\mathrm{plan}}$---under cosine decay to $1\times 10^{-6}$ after a 2000-step warmup. We clip each group's gradient to an L2 norm of $1.0$.

\textbf{Training budget.}
For baseline comparisons, we train for 90K steps on RoboCasa365-4arti and 150K on PartNet-Mani. The measured reasoning and planning ablations use 20K steps per RoboCasa category.

% \textbf{Mask thresholds.}
% Mask channels are binarized per dataset in the order object/movable/handle: $[0.1,\,0.1,\,0.005]$ for all views on PartNet-Mani, and $[0.1,\,0.1,\,0.01]$ for the left and right views against $[0.5,\,0.1,\,0.05]$ for the wrist view on RoboCasa365-4arti.

\subsection{Intermediate Reasoning Results}
\label{sec:exp-artic}
We evaluate structured articulation reasoning on the unseen test sets of RoboCasa365-4arti and PartNet-Mani. Following our dynamic planning representation, we compute the mean angular error of predicted directions across five signed joint-angle offsets and report results per view (\cref{tab:artic-axis}). Our model achieves robust estimates, with errors of $3^\circ$--$4^\circ$ on RoboCasa365-4arti and even lower errors on PartNet-Mani.

\begin{table}[t]
\centering
\caption{Commanded motion and radial direction angular error on unseen set, in degrees. L, R, and W are the left, right, and wrist cameras.}
\label{tab:artic-axis}
\resizebox{\columnwidth}{!}{%
\setlength{\aboverulesep}{0.15ex}%
\setlength{\belowrulesep}{0.25ex}%
\renewcommand{\arraystretch}{0.82}%
\begin{tabular}{lcccccccc}
\toprule
& \multicolumn{4}{c}{Commanded Motion Direction} & \multicolumn{4}{c}{Radial Direction} \\
\cmidrule(lr){2-5} \cmidrule(lr){6-9}
Task & L & R & W & Avg. & L & R & W & Avg. \\
\midrule
\textit{RoboCasa365-4arti} \\
\quad Microwave & 2.07 & 2.04 & 6.01 & 3.37 & 2.01 & 2.07 & 6.07 & 3.38 \\
\quad Fridge drawer & 0.13 & 0.12 & 5.36 & 1.87 & -- & -- & -- & -- \\
\quad Oven & 2.13 & 2.29 & 6.16 & 3.53 & 2.12 & 2.25 & 6.22 & 3.53 \\
\quad Toaster-oven door & 3.21 & 3.46 & 7.68 & 4.78 & 3.32 & 3.52 & 7.11 & 4.65 \\
\textit{PartNet-Mani} & 1.30 & 1.37 & 2.00 & 1.56 & 2.29 & 2.51 & 2.92 & 2.57 \\
\bottomrule
\end{tabular}}
\end{table}

We also report the semantic articulation predictions in \cref{tab:artic-mask}.

\begin{table}[t]
\centering
\caption{Articulation semantic reasoning and $\sigma$ accuracy on the unseen set. Entries are IoUs for object, movable, and handle segmentation (Avg.\ is the patch-level mean; L/R have fewer patches) and accuracies for $\sigma$, joint type, and handle type. Handle type is omitted for RoboCasa365-4arti.}
\label{tab:artic-mask}
\resizebox{\columnwidth}{!}{%
\setlength{\tabcolsep}{2.2pt}%
\begin{tabular}{l cccc cccc cccc ccc}
\toprule
& \multicolumn{4}{c}{Object} & \multicolumn{4}{c}{Movable} & \multicolumn{4}{c}{Handle} \\
\cmidrule(lr){2-5} \cmidrule(lr){6-9} \cmidrule(lr){10-13}
Task & L & R & W & Avg. & L & R & W & Avg. & L & R & W & Avg. & $\sigma$ & Joint & Handle \\
\midrule
RoboCasa365-4arti & 0.67 & 0.62 & 0.94 & 0.88 & 0.75 & 0.67 & 0.85 & 0.83 & 0.47 & 0.46 & 0.48 & 0.52 & 1.00 & 1.00 & -- \\
PartNet-Mani & 0.51 & 0.38 & 0.88 & 0.84 & 0.67 & 0.66 & 0.96 & 0.95 & 0.02 & 0.01 & 0.92 & 0.83 & 1.00 & 1.00 & 1.00 \\
\bottomrule
\end{tabular}}
\end{table}

\begin{figure*}[t]
\centering
\renewcommand{\thefigure}{\arabic{figure}.1}
\includegraphics[width=\textwidth]{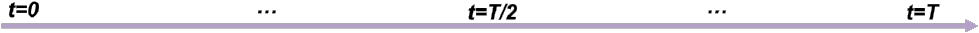}\\[4pt]
\includegraphics[width=\textwidth]{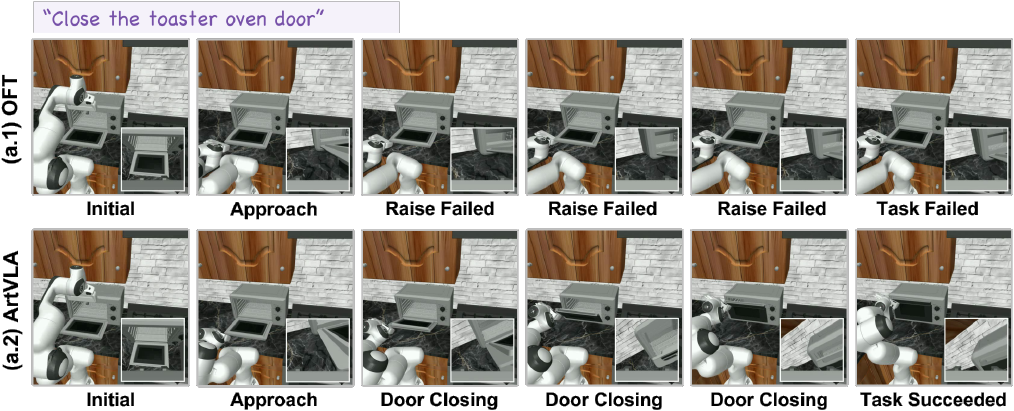}
\caption{Qualitative results on RoboCasa365-4arti (to be continued).}
\label{fig:qual-robocasa}
\end{figure*}
\begin{figure*}[p]
\addtocounter{figure}{-1}
\renewcommand{\thefigure}{\arabic{figure}.2}
\centering
\includegraphics[width=0.97\textwidth]{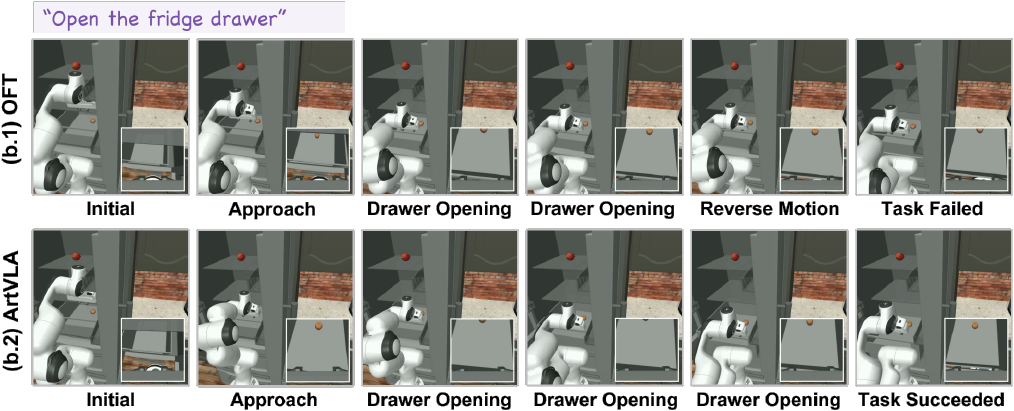}\\[4pt]
\includegraphics[width=0.97\textwidth]{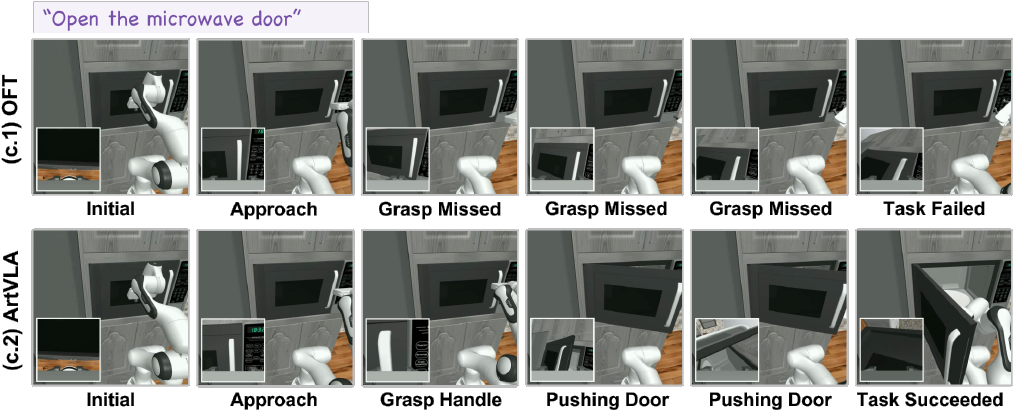}\\[4pt]
\includegraphics[width=0.97\textwidth]{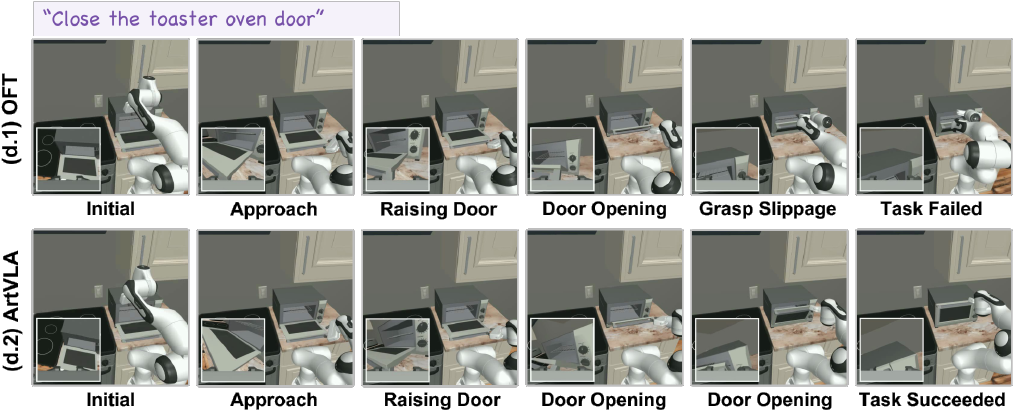}
\caption{Qualitative results on RoboCasa365-4arti (continued).}
\label{fig:qual-robocasa-cont}
\end{figure*}
\begin{figure*}[p]
\renewcommand{\thefigure}{\arabic{figure}.1}
\centering
\includegraphics[width=0.97\textwidth]{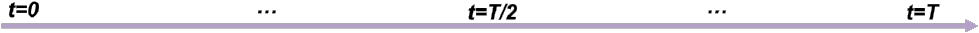}\\[4pt]
\includegraphics[width=0.97\textwidth]{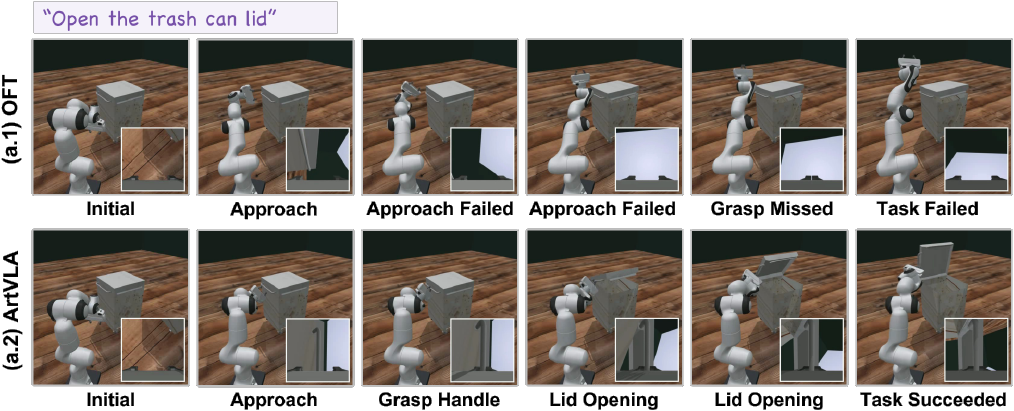}\\[4pt]
\includegraphics[width=0.97\textwidth]{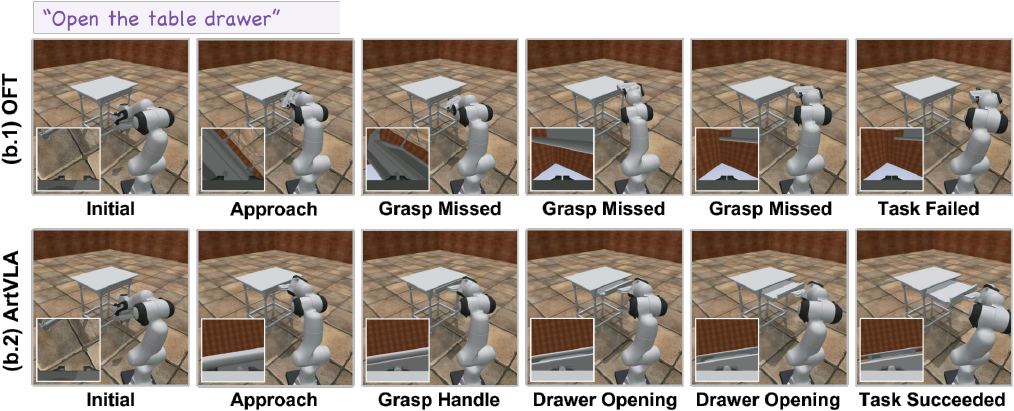}\\[4pt]
\includegraphics[width=0.97\textwidth]{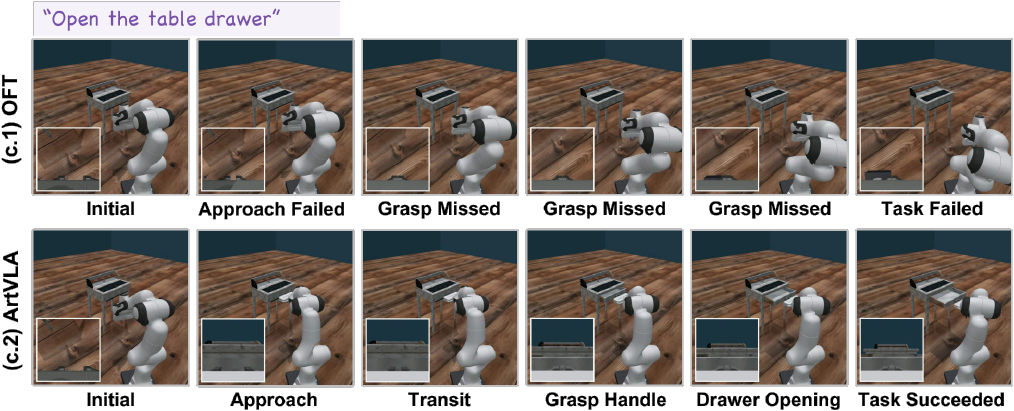}
\caption{Qualitative results on PartNet-Mani (to be continued).}
\label{fig:qual-partnet}
\end{figure*}
\begin{figure*}[p]
\addtocounter{figure}{-1}
\renewcommand{\thefigure}{\arabic{figure}.2}
\centering
\includegraphics[width=0.97\textwidth]{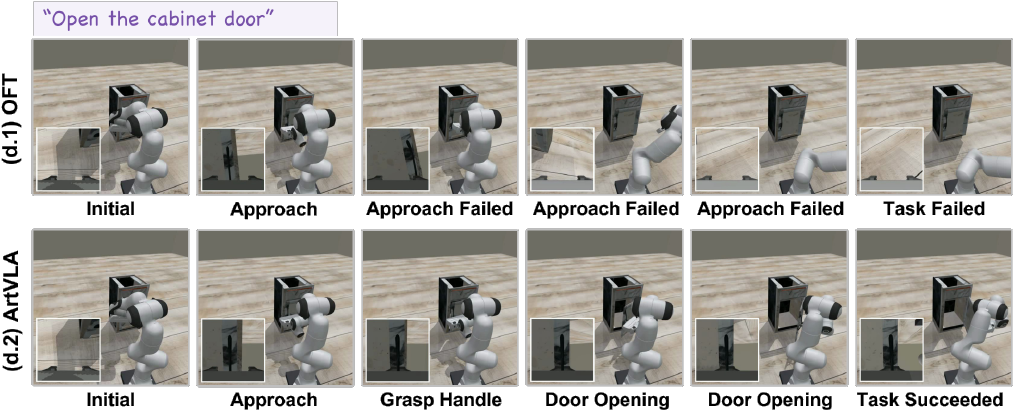}\\[4pt]
\includegraphics[width=0.97\textwidth]{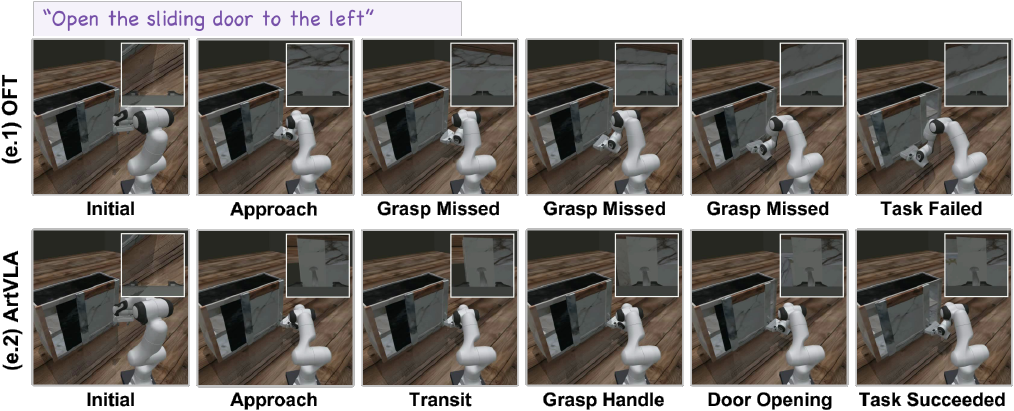}\\[4pt]
\includegraphics[width=0.97\textwidth]{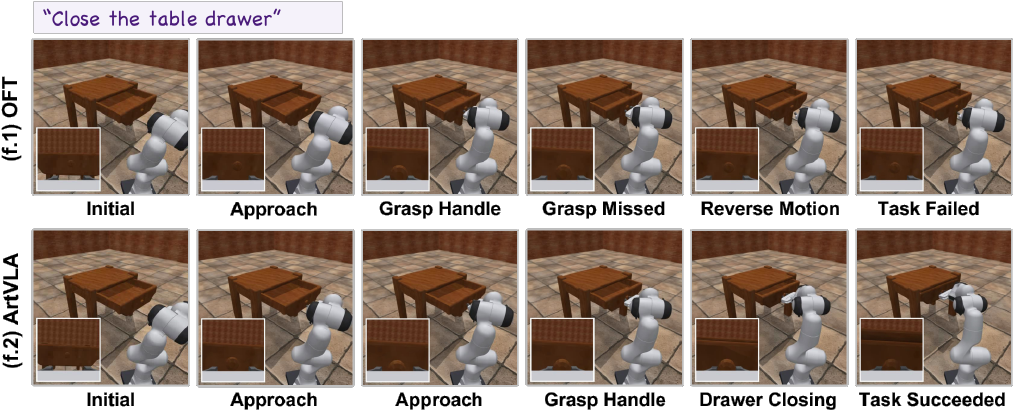}
\caption{Qualitative results on PartNet-Mani (continued).}
\label{fig:qual-partnet-cont}
\end{figure*}
\begin{figure*}[p]
\addtocounter{figure}{-1}
\renewcommand{\thefigure}{\arabic{figure}.3}
\centering
\includegraphics[width=0.97\textwidth]{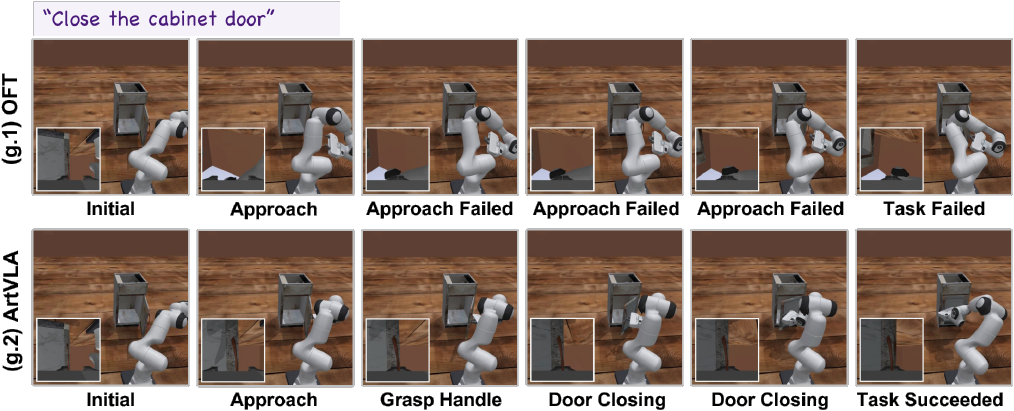}\\[4pt]
\includegraphics[width=0.97\textwidth]{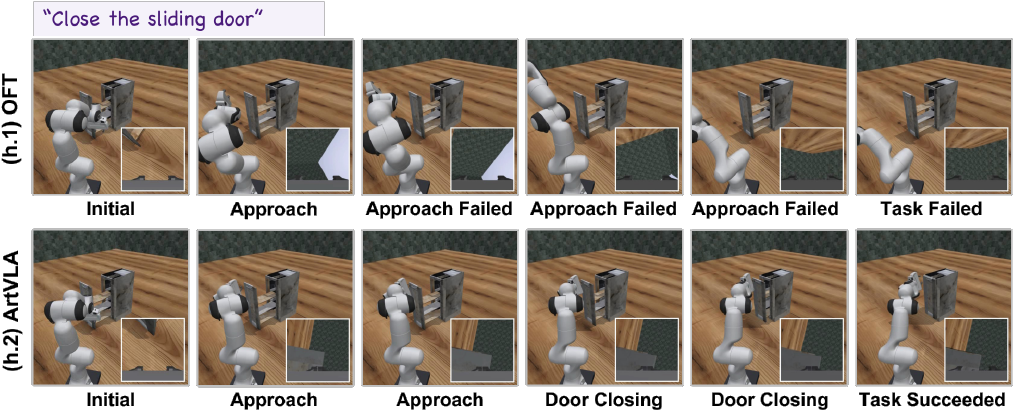}
\caption{Qualitative results on PartNet-Mani (continued).}
\label{fig:qual-partnet-close}
\end{figure*}
\begin{figure*}[p]
\renewcommand{\thefigure}{\arabic{figure}.1}
\centering
\includegraphics[width=0.97\textwidth]{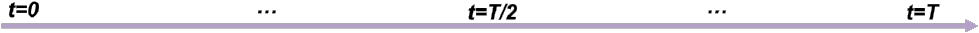}\\[4pt]
\includegraphics[width=0.97\textwidth]{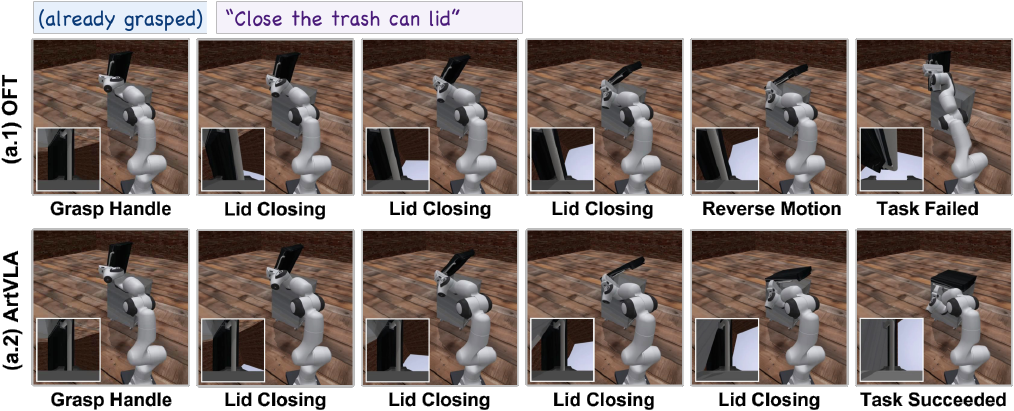}\\[4pt]
\includegraphics[width=0.97\textwidth]{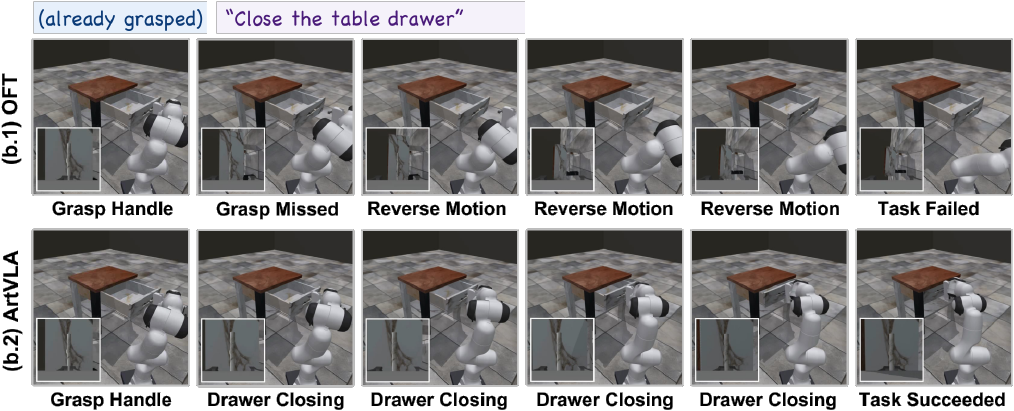}\\[4pt]
\includegraphics[width=0.97\textwidth]{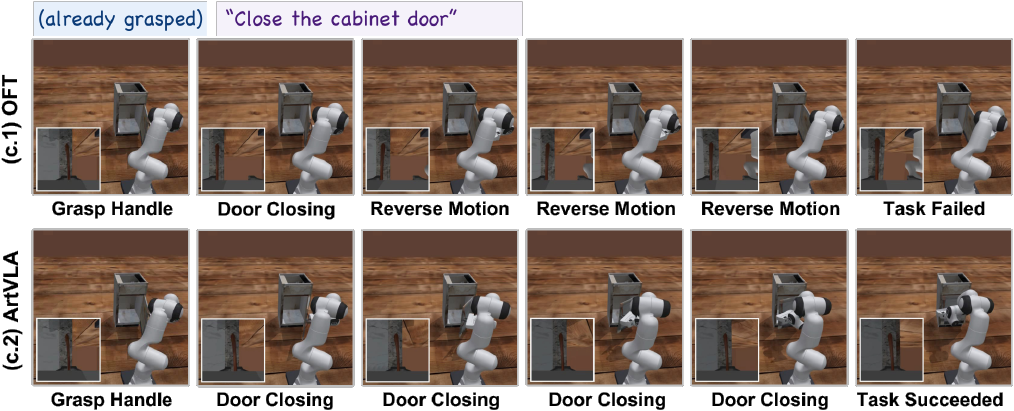}
\caption{Post-grasp qualitative results on PartNet-Mani (to be continued).}
\label{fig:qual-postgrasp}
\end{figure*}
\begin{figure*}[p]
\addtocounter{figure}{-1}
\renewcommand{\thefigure}{\arabic{figure}.2}
\centering
\includegraphics[width=0.97\textwidth]{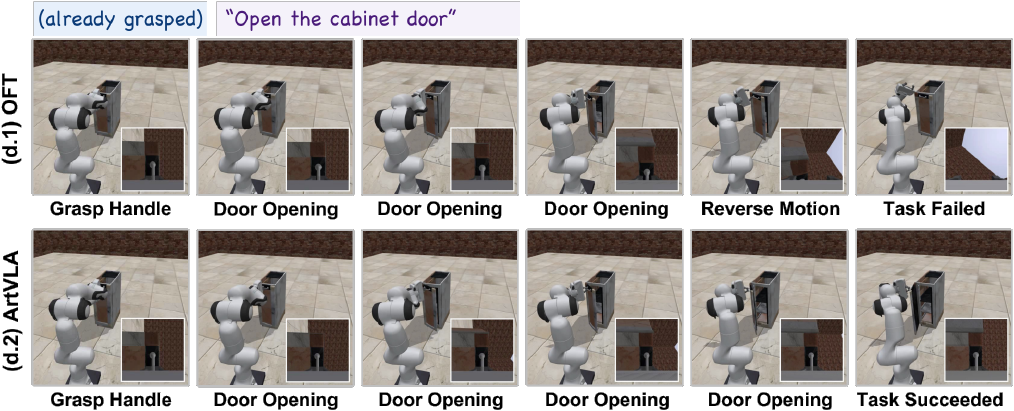}\\[4pt]
\includegraphics[width=0.97\textwidth]{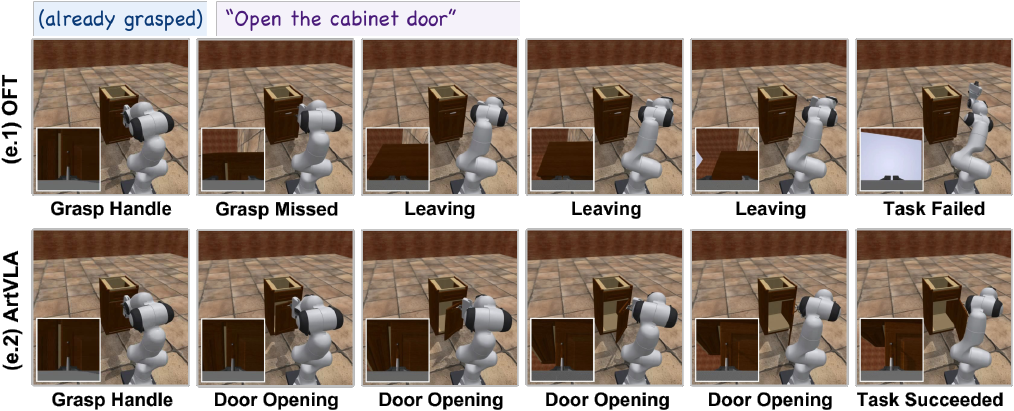}
\caption{Post-grasp qualitative results on PartNet-Mani (continued).}
\label{fig:qual-postgrasp-cont}
\end{figure*}

\begin{figure}[H]
\gridbox{%
\includegraphics[width=\linewidth]{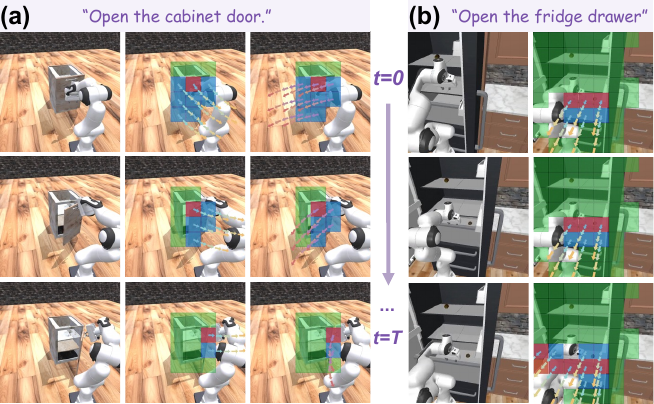}
\caption{Rollouts of ArtVLA on (a) a PartNet-Mani cabinet door and (b) a RoboCasa365-4arti fridge drawer.}
\label{fig:teaser3}
}
\end{figure}

\Cref{fig:teaser3} visualizes two rollouts using ArtVLA from $t{=}0$ to $t{=}T$. Columns 1 and 4: observations. Columns 2 and 5: predicted motion direction flow. Column 3: radial flow. The color of the predicted masks follows \cref{fig:model_overview}(a).

We compare the commanded motion flow (\cref{eq:query}) predicted from each observation frame, queried at the offsets defined in \cref{sec:exp-setup}, with the corresponding five future end-effector displacements. We report the mean cosine similarity separately for the grasp and non-grasp phases (\cref{tab:flow-ee}). During grasping the end effector should follow the commanded direction, so the cosine is positive; on non-grasp frames it should not align, so the cosine is near zero or negative.

\begin{table}[t]
\centering
\caption{Mean cosine similarity between the predicted commanded motion flow and future end-effector displacements during grasp and non-grasp phases.}
\label{tab:flow-ee}
\begin{tabular}{lcc}
\toprule
Dataset & Grasp & Non-grasp \\
\midrule
RoboCasa365-4arti & $0.809$ & $-0.232$ \\
PartNet-Mani & $0.916$ & $0.069$ \\
\bottomrule
\end{tabular}
\end{table}

\subsection{Robot Manipulation Results}
\label{sec:exp-manip}
We report the success rate of the policy model on different sets and, to measure how completely each task is achieved, additionally report the mean reach norm (the average extent to which the articulated object reaches the target open/closed state). Further details of the success criterion are provided in Appendix~\Cref{app:success}. Our ArtVLA improves every reported cell (\cref{tab:policy-full}): Seen set success rises from $64.8\%$ to $78.3\%$ and Unseen set success from $48.5\%$ to $62.5\%$ on RoboCasa365-4arti, and from $37.6\%$ to $51.7\%$ and from $32.2\%$ to $47.0\%$ on PartNet-Mani, with reach norm moving in the same direction.

\begin{table}[t]
\centering
\caption{Policy evaluation. Each cell shows success rate (\%) with reach norm in the lower right. Params. denotes the parameter count of the vision-language backbone and excludes task-specific heads. Dashes denote results not yet available. Gray rows group methods; blue rows denote ArtVLA variants.}
\label{tab:policy-full}
\footnotesize
\setlength{\tabcolsep}{3pt}
\renewcommand{\arraystretch}{1.08}
\newcommand{\pr}[2]{#1\textsubscript{\textcolor{black!45}{#2}}}
\resizebox{\columnwidth}{!}{%
\begin{tabular}{@{}lcccc@{}}
\toprule
\multicolumn{5}{@{}l@{}}{\textit{RoboCasa365-4arti}} \\
\textbf{Method} & \textbf{Params.} & \textbf{Seen} & \textbf{Unseen} & \textbf{Avg.} \\
\midrule
\rowcolor{black!6}\multicolumn{5}{l}{\textbf{Direct Action Policy}} \\
OFT (Qwen2.5-VL-3B)~\cite{openvla_oft} & $\sim$3B & \pr{64.8}{0.70} & \pr{48.5}{0.57} & \pr{59.3}{0.66} \\
\midrule
\rowcolor{black!6}\multicolumn{5}{l}{\textbf{Spatial / Geometric Modeling}} \\
Spatial Forcing (Qwen2.5-VL-3B)~\cite{spatialforcing} & $\sim$3B & \pr{73.0}{0.80} & \pr{53.4}{0.59} & \pr{66.3}{0.73} \\
SpatialVLA~\cite{spatialvla} & $\sim$4B & \pr{53.9}{0.62} & \pr{38.7}{0.48} & \pr{48.8}{0.57} \\
\midrule
\rowcolor{black!6}\multicolumn{5}{l}{\textbf{Predictive World-Action Modeling}} \\
WorldVLA (Qwen2.5-VL-3B)~\cite{worldvla} & $\sim$3B & \pr{52.0}{0.55} & \pr{32.8}{0.45} & \pr{45.5}{0.51} \\
UP-VLA (Show-o-1.3B)~\cite{upvla} & $\sim$1.3B & \pr{50.6}{0.54} & \pr{37.5}{0.39} & \pr{46.2}{0.49} \\
DreamVLA~\cite{dreamvla} & $\sim$0.3B & \pr{13.5}{0.23} & \pr{3.7}{0.14} & \pr{10.2}{0.20} \\
GR-1 (SmolVLM-256M)~\cite{gr1} & $\sim$0.26B & \pr{30.3}{0.35} & \pr{21.1}{0.31} & \pr{27.2}{0.34} \\
\midrule
\rowcolor{blue!6} \textbf{ArtVLA (SmolVLM-256M~\cite{smolvlm})} & $\sim$0.26B & \pr{32.2}{0.40} & \pr{22.1}{0.29} & \pr{28.8}{0.37} \\
\rowcolor{blue!6} \textbf{ArtVLA (SmolVLM-500M)} & $\sim$0.5B & \pr{51.5}{0.59} & \pr{39.0}{0.49} & \pr{47.3}{0.56} \\
\rowcolor{blue!6} \textbf{ArtVLA (Show-o-1.3B~\cite{showo})} & $\sim$1.3B & \pr{53.4}{0.57} & \pr{41.4}{0.54} & \pr{49.3}{0.56} \\
\rowcolor{blue!6} \textbf{ArtVLA (Qwen2.5-VL-3B)} & $\sim$3B & \pr{\textbf{78.3}}{\textbf{0.83}} & \pr{\textbf{62.5}}{\textbf{0.70}} & \pr{\textbf{72.9}}{\textbf{0.79}} \\
\midrule
\multicolumn{5}{@{}l@{}}{\textit{PartNet-Mani}} \\
\textbf{Method} & \textbf{Params.} & \textbf{Seen} & \textbf{Unseen} & \textbf{Avg.} \\
\midrule
OFT (Qwen2.5-VL-3B)~\cite{openvla_oft} & $\sim$3B & \pr{37.6}{0.53} & \pr{32.2}{0.45} & \pr{36.0}{0.51} \\
Spatial Forcing (Qwen2.5-VL-3B)~\cite{spatialforcing} & $\sim$3B & \pr{42.0}{0.56} & \pr{37.0}{0.49} & \pr{40.5}{0.54} \\
\rowcolor{blue!6} \textbf{ArtVLA (Qwen2.5-VL-3B)} & $\sim$3B & \pr{\textbf{51.7}}{\textbf{0.64}} & \pr{\textbf{47.0}}{\textbf{0.60}} & \pr{\textbf{50.3}}{\textbf{0.63}} \\
\bottomrule
\end{tabular}}
\end{table}

\subsection{Ablation Study}
\label{sec:exp-ablation}

\definecolor{oftblue}{HTML}{1A365D}
\definecolor{planpur}{HTML}{6B2D8B}
\definecolor{timelilac}{HTML}{8E6BB0}

\pgfplotsset{
  policycurve/.style={
    scale only axis, axis lines=left,
    axis line style={black!75, line width=0.6pt},
    tick style={black!55, line width=0.5pt},
    tick label style={font=\normalsize, inner sep=1.5pt},
    label style={font=\normalsize},
    title style={font=\large\bfseries, yshift=-1pt},
    xlabel style={yshift=1pt},
    xmin=4200, xmax=20800, scaled x ticks=false,
    xtick={5000,10000,15000,20000}, xticklabels={5k,10k,15k,20k},
    ymin=0, ymax=1, ytick={0,0.2,0.4,0.6,0.8,1.0},
    grid=major, major grid style={black!10, line width=0.4pt},
    legend style={
      at={(0.03,0.97)}, anchor=north west,
      font=\small, draw=none, fill=white, fill opacity=0.9, text opacity=1,
      inner sep=1.4pt, row sep=0pt, legend cell align=left,
    },
    clip=true,
    every axis plot/.append style={line width=1.1pt, mark size=2.2pt, mark options={solid}},
  },
  oftline/.style={oftblue, mark=*},
  planline/.style={planpur, mark=square*},
  timeline/.style={timelilac, mark=triangle*, densely dashed, mark options={solid, fill=timelilac}},
}

\usetikzlibrary{calc}

\newcommand{\policylegend}{%
\begin{tikzpicture}[baseline=-0.55ex]
\draw[oftblue, line width=1.1pt] (0,0) -- (0.62,0);
\fill[oftblue] (0.31,0) circle (1.55pt);
\node[anchor=west, font=\scriptsize, inner sep=1pt] (oft) at (0.74,0) {w/o reasoning (degraded to OFT)};
\draw[timelilac, line width=1.1pt, densely dashed] ($(oft.east)+(0.32,0)$) -- ++(0.16,0);
\draw[timelilac, line width=1.1pt, densely dashed] ($(oft.east)+(0.56,0)$) -- ++(0.16,0);
\fill[timelilac] ($(oft.east)+(0.52,2.05pt)$) -- ++(-2.05pt,-3.7pt) -- ++(4.1pt,0) -- cycle;
\node[anchor=west, font=\scriptsize, inner sep=1pt] (sep) at ($(oft.east)+(0.82,0)$) {w reasoning (separated plan)};
\draw[planpur, line width=1.1pt] ($(sep.east)+(0.32,0)$) -- ++(0.62,0);
\fill[planpur] ($(sep.east)+(0.63,0)+(-1.45pt,-1.45pt)$) rectangle ($(sep.east)+(0.63,0)+(1.45pt,1.45pt)$);
\node[anchor=west, font=\scriptsize, inner sep=1pt] at ($(sep.east)+(1.08,0)$) {\textbf{ArtVLA (Ours, Full Model)}};
\end{tikzpicture}%
}

The ablation examines how the dynamic plan is represented and attached to visual tokens (\cref{sec:planning}). The \emph{joint representation} of ArtVLA concatenates structure and flow along the feature dimension of each visual token in \cref{eq:scatter-vec}. In contrast, the \emph{separated representation} keeps the per-token structure $s_{i,j}$ on the visual-token axis while representing flow as $K$ object-level motion tokens, one per signed angular query:
\begin{equation}
f_k=
\frac{1}{|\mathcal{V}|}
\sum_{i\in\mathcal{V}}
\operatorname{Mean}_{j\in\mathcal{M}_i}
\big[
R_i m_{i,j,k};
R_i r_{i,j,k}
\big]
\in\mathbb{R}^{6},
\label{eq:slot}
\end{equation}
where $\mathcal{V}$ denotes the views, $\mathcal{M}_i$ the movable-part tokens in view $i$, and $R_i$ the camera-to-world rotation. Thus, the separated representation combines per-token structure with $K$ object-level flow tokens $\{f_k\}$. The variant with reasoning but without plan injection uses the same articulation reasoning but does not insert the plan into the policy context.

Equally averaged over the four tasks, the \emph{joint representation} of ArtVLA is highest on Seen, Layout OOD, and Style OOD for both success and reach (\cref{tab:policy-eval}).

\begin{figure}[H]
\centering
\resizebox{\columnwidth}{!}{\begin{tikzpicture}
\begin{axis}[
  policycurve, width=7.2cm, height=4.45cm,
  at={(0cm,0cm)}, anchor=north west,
  title={Seen},
  xlabel={Training step},
  ylabel={Success rate},
  legend columns=1,
]
\addplot[oftline] coordinates {(5000, 0.3024) (10000, 0.4014) (15000, 0.5096) (20000, 0.553)};
\addlegendentry{w/o reasoning (\mbox{degraded} to OFT)}
\addplot[timeline] coordinates {(5000, 0.2994) (10000, 0.4407) (15000, 0.6250) (20000, 0.649)};
\addlegendentry{w reasoning (separated plan)}
\addplot[planline] coordinates {(5000, 0.3192) (10000, 0.4977) (15000, 0.6348) (20000, 0.662)};
\addlegendentry{\textbf{ArtVLA (Ours, Full Model)}}
\end{axis}
\begin{axis}[
  policycurve, width=7.2cm, height=4.45cm,
  at={(7.8cm,0cm)}, anchor=north west,
  title={Unseen (Layout \& Style OOD)},
  xlabel={Training step},
  legend columns=1,
]
\addplot[oftline] coordinates {(5000, 0.1925) (10000, 0.2940) (15000, 0.3535) (20000, 0.4195)};
\addplot[timeline] coordinates {(5000, 0.1940) (10000, 0.3133) (15000, 0.4421) (20000, 0.4805)};
\addplot[planline] coordinates {(5000, 0.1754) (10000, 0.3374) (15000, 0.4795) (20000, 0.5245)};
\end{axis}
\end{tikzpicture}}
\caption{Training efficiency under category-wise training, averaged over the four RoboCasa tasks. The vertical axis shows the success rate as a decimal.}
\label{fig:policy-efficiency}
\end{figure}
\begin{table}[t]
\centering
\caption{Ablation study results on RoboCasa365-4arti, equally averaged over the 4 tasks. Each cell shows success rate (\%) with reach norm in the lower right. Bold marks the best measured success and reach within each column. GT denotes a ground-truth plan component. The oracle rows report oracle injection replacing selected predicted plan components with ground truth.}
\label{tab:policy-eval}
\resizebox{\columnwidth}{!}{%
\setlength{\tabcolsep}{3.2pt}%
\newcommand{\rn}[2]{#1\textsubscript{\textcolor{black!45}{\scriptsize #2}}}
\newcommand{\rs}[2]{\textbf{#1}\textsubscript{\textcolor{black!45}{\scriptsize #2}}}
\newcommand{\rr}[2]{#1\textsubscript{\textcolor{black!45}{\textbf{\scriptsize #2}}}}
\newcommand{\rb}[2]{\textbf{#1}\textsubscript{\textcolor{black!45}{\textbf{\scriptsize #2}}}}
\begin{tabular}{@{}lccc@{}}
\toprule
\multicolumn{4}{@{}l@{}}{\textit{RoboCasa365-4arti}} \\
\textbf{Variant} & \textbf{Seen} & \textbf{Layout OOD} & \textbf{Style OOD} \\
\midrule
\rowcolor{black!6}\multicolumn{4}{l}{\textbf{(a) Reasoning and Planning}} \\
w/o reasoning (\mbox{degraded} to OFT)
& \rn{55.3\%}{0.647} & \rn{40.1\%}{0.532} & \rn{43.8\%}{0.524} \\
w/ reasoning (w/o plan)
& \rn{57.8\%}{0.662} & \rn{42.5\%}{0.564} & \rn{44.2\%}{0.539} \\
w/ reasoning (mask-only plan)
& \rn{59.1\%}{0.605} & \rn{40.0\%}{0.431} & \rn{42.4\%}{0.489} \\
w/ reasoning (separated plan)
& \rn{64.9\%}{0.740} & \rn{47.5\%}{0.621} & \rn{48.6\%}{0.609} \\
\midrule
\rowcolor{black!6}\multicolumn{4}{l}{\textbf{(b) Camera Embedding}} \\
w/o camera embedding & \rn{63.6\%}{0.673} & \rn{45.4\%}{0.604} & \rn{49.0\%}{0.557} \\
\midrule
\rowcolor{blue!6}\textbf{ArtVLA (Ours, Full Model)}
& \rb{66.2\%}{0.745} & \rb{52.4\%}{0.701} & \rb{52.5\%}{0.649} \\
\midrule
\rowcolor{black!6}\multicolumn{4}{l}{\textbf{(c) Oracle Plan Injection}} \\
GT Mask Plan Injected & \rn{67.4\%}{0.749} & \rn{53.4\%}{0.730} & \rn{53.6\%}{0.654} \\
GT Flow-Field Plan Injected & \rn{66.7\%}{0.738} & \rn{52.9\%}{0.719} & \rn{53.0\%}{0.645} \\
GT Full Plan Injected & \rn{68.2\%}{0.753} & \rn{55.1\%}{0.744} & \rn{55.6\%}{0.664} \\
\bottomrule
\end{tabular}}
\end{table}
\subsection{Training Efficiency}
\label{sec:exp-efficiency}

\Cref{fig:policy-efficiency} reports the mean results across the tasks of the ablation study, and measures training efficiency. ArtVLA is the most step-efficient, reaching comparable performance about 8K steps earlier than OFT, and the highest success rate in \cref{tab:policy-eval}: $66.2\%$ on Seen, $52.4\%$ on Layout OOD, and $52.5\%$ on Style OOD, against $55.3\%$, $40.1\%$, and $43.8\%$ without reasoning and $64.9\%$, $47.5\%$, and $48.6\%$ for the separated plan.

\subsection{Qualitative Results}
\label{app:qual}

 \Cref{fig:qual-robocasa,fig:qual-robocasa-cont,fig:qual-partnet,fig:qual-partnet-cont,fig:qual-partnet-close,fig:qual-postgrasp,fig:qual-postgrasp-cont} present qualitative rollout comparisons between ArtVLA and OFT under the experimental settings described in the main paper. Frames are arranged chronologically from left to right, with wrist-camera views shown as insets. The post-grasp rollouts (\Cref{fig:qual-postgrasp,fig:qual-postgrasp-cont}) start with the gripper holding the handle, isolating manipulation performance from approach and grasp success.

In \Cref{fig:qual-robocasa,fig:qual-robocasa-cont,fig:qual-partnet,fig:qual-partnet-cont,fig:qual-partnet-close}, OFT frequently fails during approach or grasping, i.e., the end effector fails to reach or hold the handle. ArtVLA mitigates these failures by reasoning the localization of the movable part and handle. The baseline also exhibits manipulation failures, including failure to execute the instructed motion, unintended motion directions, and gripper slippage, as shown in \Cref{fig:qual-robocasa} (a.1), \Cref{fig:qual-robocasa-cont} (b.1) and (d.1), and \Cref{fig:qual-partnet-cont} (f.1).

Failures also persist in post-grasp rollouts. Despite the initial grasp, OFT may lose contact with the handle and move in an unintended direction, resulting in task failure (\Cref{fig:qual-postgrasp} (b.1) and \Cref{fig:qual-postgrasp-cont} (e.1)). The baseline still shows instructional misalignment, as shown in \Cref{fig:qual-postgrasp} (a.1), (b.1), and (c.1), and \Cref{fig:qual-postgrasp-cont} (d.1). In contrast, ArtVLA achieves more reliable manipulation by combining articulation reasoning with instruction-aware dynamic planning, generating motions that respect articulation constraints.

\section{Conclusion}

We presented ArtVLA, a unified VLA framework for articulated object manipulation that integrates structured articulation reasoning with instruction-conditioned dynamic planning. By explicitly representing part-level semantics, articulation parameters, and dynamic geometric flow, ArtVLA provides physically grounded guidance for action generation. Experiments on RoboCasa365-4arti and our PartNet-Mani benchmark demonstrate consistent improvements over existing VLA baselines. These results highlight the benefits of explicit intermediate articulation reasoning for robust manipulation across articulated objects.

\clearpage
{
    \small
    \section*{LLM Usage Statement}
    We used ChatGPT only for grammar and phrasing of the manuscript, and Cursor to draft portions of the implementation. Qwen2.5-VL-3B is the vision-language backbone of ArtVLA and is part of the method. We used Qwen3.5-122B-A10B to tag the text instructions for PartNet-Mani and checked every instruction manually. Figures were drawn by the authors. The authors reviewed all AI-assisted text, code, and data.

    \bibliographystyle{ieeenat_fullname}
    \bibliography{main}

@inproceedings{partnetmobility,
  title     = {{SAPIEN}: A SimulAted Part-based Interactive ENvironment},
  author    = {Xiang, Fanbo and Qin, Yuzhe and Mo, Kaichun and Xia, Yikuan and Zhu, Hao and Liu, Fangchen and Liu, Minghua and Jiang, Hanxiao and Yuan, Yifu and Wang, He and Yi, Li and Chang, Angel X. and Guibas, Leonidas J. and Su, Hao},
  booktitle = {IEEE/CVF Conference on Computer Vision and Pattern Recognition (CVPR)},
  year      = {2020}
}

@inproceedings{openvla,
  title     = {{OpenVLA}: An Open-Source Vision-Language-Action Model},
  author    = {Kim, Moo Jin and Pertsch, Karl and Karamcheti, Siddharth and Xiao, Ted and Balakrishna, Ashwin and Nair, Suraj and Rafailov, Rafael and Foster, Ethan and Lam, Grace and Sanketi, Pannag and Vuong, Quan and Kollar, Thomas and Burchfiel, Benjamin and Tedrake, Russ and Sadigh, Dorsa and Levine, Sergey and Liang, Percy and Finn, Chelsea},
  booktitle = {Conference on Robot Learning (CoRL)},
  year      = {2024}
}

@inproceedings{spatialforcing,
  title     = {Spatial Forcing: Implicit Spatial Representation Alignment for Vision-Language-Action Model},
  author    = {Li, Fuhao and Song, Wenxuan and Zhao, Han and Wang, Jingbo and Ding, Pengxiang and Wang, Donglin and Zeng, Long and Li, Haoang},
  booktitle = {International Conference on Learning Representations (ICLR)},
  year      = {2026}
}

@inproceedings{film,
  title     = {{FiLM}: Visual Reasoning with a General Conditioning Layer},
  author    = {Perez, Ethan and Strub, Florian and de Vries, Harm and Dumoulin, Vincent and Courville, Aaron},
  booktitle = {AAAI Conference on Artificial Intelligence},
  year      = {2018}
}

@inproceedings{transformer,
  title     = {Attention Is All You Need},
  author    = {Vaswani, Ashish and Shazeer, Noam and Parmar, Niki and Uszkoreit, Jakob and Jones, Llion and Gomez, Aidan N. and Kaiser, {\L}ukasz and Polosukhin, Illia},
  booktitle = {Advances in Neural Information Processing Systems (NeurIPS)},
  year      = {2017}
}

@article{starvla,
  title         = {{StarVLA}: A Lego-like Codebase for Vision-Language-Action Model Developing},
  author        = {{StarVLA Community}},
  journal       = {arXiv preprint arXiv:2604.05014},
  year          = {2026},
  eprint        = {2604.05014},
  archivePrefix = {arXiv},
  primaryClass  = {cs.RO}
}

@inproceedings{robocasa365,
  title         = {{RoboCasa365}: A Large-Scale Simulation Framework for Training and Benchmarking Generalist Robots},
  author        = {Nasiriany, Soroush and Nasiriany, Sepehr and Maddukuri, Abhiram and Zhu, Yuke},
  booktitle     = {International Conference on Learning Representations (ICLR)},
  year          = {2026},
  eprint        = {2603.04356},
  archivePrefix = {arXiv}
}

@inproceedings{robocasa,
  title     = {{RoboCasa}: Large-Scale Simulation of Household Tasks for Generalist Robots},
  author    = {Nasiriany, Soroush and Maddukuri, Abhiram and Zhang, Lance and Parikh, Adeet and Lo, Aaron and Joshi, Abhishek and Mandlekar, Ajay and Zhu, Yuke},
  booktitle = {Robotics: Science and Systems (RSS)},
  year      = {2024}
}

@inproceedings{libero,
  title     = {{LIBERO}: Benchmarking Knowledge Transfer for Lifelong Robot Learning},
  author    = {Liu, Bo and Zhu, Yifeng and Gao, Chongkai and Feng, Yihao and Liu, Qiang and Zhu, Yuke and Stone, Peter},
  booktitle = {Advances in Neural Information Processing Systems (NeurIPS)},
  year      = {2023},
  eprint    = {2306.03310},
  archivePrefix = {arXiv}
}

@inproceedings{mujoco,
  title     = {{MuJoCo}: A Physics Engine for Model-Based Control},
  author    = {Todorov, Emanuel and Erez, Tom and Tassa, Yuval},
  booktitle = {IEEE/RSJ International Conference on Intelligent Robots and Systems (IROS)},
  year      = {2012},
  pages     = {5026--5033}
}

@inproceedings{timellm,
  title     = {{Time-LLM}: Time Series Forecasting by Reprogramming Large Language Models},
  author    = {Jin, Ming and Wang, Shiyu and Ma, Lintao and Chu, Zhixuan and Zhang, James Y. and Shi, Xiaoming and Chen, Pin-Yu and Liang, Yuxuan and Li, Yuan-Fang and Pan, Shirui and Wen, Qingsong},
  booktitle = {International Conference on Learning Representations (ICLR)},
  year      = {2024},
  eprint    = {2310.01728},
  archivePrefix = {arXiv}
}

@article{qwen25vl,
  title         = {{Qwen2.5-VL} Technical Report},
  author        = {Bai, Shuai and Chen, Keqin and Liu, Xuejing and Wang, Jialin and Ge, Wenbin and Song, Sibo and Dang, Kai and Wang, Peng and Wang, Shijie and Tang, Jun and Zhong, Humen and Zhu, Yuanzhi and Yang, Mingkun and Li, Zhaohai and Wan, Jianqiang and Wang, Pengfei and Ding, Wei and Fu, Zheren and Xu, Yiheng and Ye, Jiabo and Zhang, Xi and Xie, Tianbao and Cheng, Zesen and Zhang, Hang and Yang, Zhibo and Xu, Haiyang and Lin, Junyang},
  journal       = {arXiv preprint arXiv:2502.13923},
  year          = {2025},
  eprint        = {2502.13923},
  archivePrefix = {arXiv}
}

@inproceedings{plucker_lfn,
  title     = {Light Field Networks: Neural Scene Representations with Single-Evaluation Rendering},
  author    = {Sitzmann, Vincent and Rezchikov, Semon and Freeman, William T. and Tenenbaum, Joshua B. and Durand, Fr{\'e}do},
  booktitle = {Advances in Neural Information Processing Systems (NeurIPS)},
  year      = {2021},
  eprint    = {2106.02634},
  archivePrefix = {arXiv}
}

@inproceedings{openvla_oft,
  title     = {Fine-Tuning Vision-Language-Action Models: Optimizing Speed and Success},
  author    = {Kim, Moo Jin and Finn, Chelsea and Liang, Percy},
  booktitle = {Robotics: Science and Systems (RSS)},
  year      = {2025},
  eprint    = {2502.19645},
  archivePrefix = {arXiv}
}

@inproceedings{pyroki,
  title     = {{PyRoki}: A Modular Toolkit for Robot Kinematic Optimization},
  author    = {Kim, Chung Min and Yi, Brent and Choi, Hongsuk and Ma, Yi and Goldberg, Ken and Kanazawa, Angjoo},
  booktitle = {IEEE/RSJ International Conference on Intelligent Robots and Systems (IROS)},
  year      = {2025},
  eprint    = {2505.03728},
  archivePrefix = {arXiv}
}

@inproceedings{eisner2022flowbot3d,
  title     = {{FlowBot3D}: Learning 3D Articulation Flow to Manipulate Articulated Objects},
  author    = {Eisner, Ben and Zhang, Harry and Held, David},
  booktitle = {Robotics: Science and Systems (RSS)},
  year      = {2022}
}

@inproceedings{flowbotpp,
  title     = {{FlowBot++}: Learning Generalized Articulated Objects Manipulation via Articulation Projection},
  author    = {Zhang, Harry and Eisner, Ben and Held, David},
  booktitle = {Conference on Robot Learning (CoRL)},
  year      = {2023}
}

@inproceedings{rt2,
  title     = {Rt-2: Vision-language-action models transfer web knowledge to robotic control},
  author    = {Zitkovich, Brianna and Yu, Tianhe and Xu, Sichun and Xu, Peng and Xiao, Ted and Xia, Fei and Wu, Jialin and Wohlhart, Paul and Welker, Stefan and Wahid, Ayzaan and others},
  booktitle = {Conference on Robot Learning},
  pages     = {2165--2183},
  year      = {2023},
  organization = {PMLR}
}

@inproceedings{pi0,
  title     = {{$\pi_0$}: A Vision-Language-Action Flow Model for General Robot Control},
  author    = {Black, Kevin and Brown, Noah and Driess, Danny and Esmail, Adnan and Equi, Michael and Finn, Chelsea and Fusai, Niccolo and Groom, Lachy and Hausman, Karol and Ichter, Brian and Jakubczak, Szymon and Jones, Tim and Ke, Liyiming and Levine, Sergey and Li-Bell, Adrian and Mothukuri, Mohith and Nair, Suraj and Pertsch, Karl and Shi, Lucy Xiaoyang and Tanner, James and Vuong, Quan and Walling, Anna and Wang, Haohuan and Zhilinsky, Ury},
  booktitle = {Robotics: Science and Systems (RSS)},
  year      = {2025},
  eprint    = {2410.24164},
  archivePrefix = {arXiv}
}

@article{flowvla,
  title   = {{FlowVLA}: Visual Chain of Thought-based Motion Reasoning for Vision-Language-Action Models},
  author  = {Zhong, Zhide and Yan, Haodong and Li, Junfeng and Liu, Xiangchen and Gong, Xin and Zhang, Tianran and Song, Wenxuan and Chen, Jiayi and Zheng, Xinhu and Wang, Hesheng and Li, Haoang},
  journal = {IEEE Transactions on Robotics},
  year    = {2026},
  doi     = {10.1109/TRO.2026.3732824},
  eprint  = {2508.18269},
  archivePrefix = {arXiv}
}

@misc{videoartgs,
  title   = {{VideoArtGS}: Building Digital Twins of Articulated Objects from Monocular Video},
  author  = {Liu, Yu and Jia, Baoxiong and Lu, Ruijie and Gan, Chuyue and Chen, Huayu and Ni, Junfeng and Zhu, Song-Chun and Huang, Siyuan},
  year    = {2025},
  eprint  = {2509.17647},
  archivePrefix = {arXiv}
}

@inproceedings{articulateanymesh,
  title     = {Articulate AnyMesh: Open-Vocabulary 3D Articulated Objects Modeling},
  author    = {Qiu, Xiaowen and Yang, Jincheng and Wang, Yian and Chen, Zhehuan and Wang, Yufei and Wang, Tsun-Hsuan and Xian, Zhou and Gan, Chuang},
  booktitle = {Conference on Robot Learning (CoRL)},
  pages     = {4585--4606},
  year      = {2025},
  eprint    = {2502.02590},
  archivePrefix = {arXiv}
}

@inproceedings{cotvla,
  title     = {{CoT-VLA}: Visual Chain-of-Thought Reasoning for Vision-Language-Action Models},
  author    = {Zhao, Qingqing and Lu, Yao and Kim, Moo Jin and Fu, Zipeng and Zhang, Zhuoyang and Wu, Yecheng and Li, Zhaoshuo and Ma, Qianli and Han, Song and Finn, Chelsea and Handa, Ankur and Lin, Tsung-Yi and Wetzstein, Gordon and Liu, Ming-Yu and Xiang, Donglai},
  booktitle = {IEEE/CVF Conference on Computer Vision and Pattern Recognition (CVPR)},
  pages     = {1702--1713},
  year      = {2025}
}

@inproceedings{onetwovla,
  title     = {{OneTwoVLA}: A Unified Vision-Language-Action Model with Adaptive Reasoning},
  author    = {Lin, Fanqi and Nai, Ruiqian and Hu, Yingdong and You, Jiacheng and Zhao, Junming and Gao, Yang},
  booktitle = {International Conference on Learning Representations (ICLR)},
  year      = {2026},
  eprint    = {2505.11917},
  archivePrefix = {arXiv}
}

@inproceedings{dreamvla,
  title     = {{DreamVLA}: A Vision-Language-Action Model Dreamed with Comprehensive World Knowledge},
  author    = {Zhang, Wenyao and Liu, Hongsi and Qi, Zekun and Wang, Yunnan and Yu, Xinqiang and Zhang, Jiazhao and Dong, Runpei and He, Jiawei and Lu, Fan and Wang, He and Zhang, Zhizheng and Yi, Li and Zeng, Wenjun and Jin, Xin},
  booktitle = {Advances in Neural Information Processing Systems (NeurIPS)},
  year      = {2025}
}

@inproceedings{rt1,
  title     = {{RT-1}: Robotics Transformer for Real-World Control at Scale},
  author    = {Brohan, Anthony and Brown, Noah and Carbajal, Justice and Chebotar, Yevgen and Dabis, Joseph and Finn, Chelsea and Gopalakrishnan, Keerthana and others},
  booktitle = {Robotics: Science and Systems (RSS)},
  year      = {2023},
  doi       = {10.15607/RSS.2023.XIX.025}
}

@inproceedings{pi05,
  title     = {{$\pi_{0.5}$}: a Vision-Language-Action Model with Open-World Generalization},
  author    = {Physical Intelligence and Black, Kevin and Brown, Noah and Darpinian, James and Dhabalia, Karan and Driess, Danny and Esmail, Adnan and Equi, Michael and Finn, Chelsea and Fusai, Niccolo and others},
  booktitle = {Conference on Robot Learning (CoRL)},
  pages     = {17--40},
  year      = {2025},
  eprint    = {2504.16054},
  archivePrefix = {arXiv},
  primaryClass  = {cs.LG}
}

@misc{gr00tn1,
  title   = {{GR00T N1}: An Open Foundation Model for Generalist Humanoid Robots},
  author  = {{NVIDIA} and Bjorck, Johan and Casta\~{n}eda, Fernando and Cherniadev, Nikita and Da, Xingye and Ding, Runyu and Fan, Linxi ``Jim'' and Fang, Yu and Fox, Dieter and Hu, Fengyuan and others},
  year    = {2025},
  eprint  = {2503.14734},
  archivePrefix = {arXiv},
  primaryClass  = {cs.RO}
}

@inproceedings{ecot,
  title     = {Robotic Control via Embodied Chain-of-Thought Reasoning},
  author    = {Zawalski, Micha{\l} and Chen, William and Pertsch, Karl and Mees, Oier and Finn, Chelsea and Levine, Sergey},
  booktitle = {International Conference on Learning Representations (ICLR)},
  year      = {2025}
}

@inproceedings{thinkact,
  title     = {ThinkAct: Vision-Language-Action Reasoning via Reinforced Visual Latent Planning},
  author    = {Huang, Chi-Pin and Wu, Yueh-Hua and Chen, Min-Hung and Wang, Yu-Chiang Frank and Yang, Fu-En},
  booktitle = {Advances in Neural Information Processing Systems (NeurIPS)},
  year      = {2025}
}

@inproceedings{molmoact,
  title     = {MolmoAct: Action Reasoning Models that can Reason in Space},
  author    = {Lee, Jason and Duan, Jiafei and Fang, Haoquan and Deng, Yuquan and Liu, Shuo and Li, Boyang and Fang, Bohan and Zhang, Jieyu and Wang, Yi Ru and Lee, Sangho and others},
  booktitle = {IEEE International Conference on Robotics and Automation (ICRA)},
  year      = {2026},
  eprint    = {2508.07917},
  archivePrefix = {arXiv},
  primaryClass  = {cs.RO}
}

@article{worldvla,
  title   = {{WorldVLA}: Towards Autoregressive Action World Model},
  author  = {Cen, Jun and Yu, Chaohui and Yuan, Hangjie and Jiang, Yuming and Huang, Siteng and Guo, Jiayan and Li, Xin and Song, Yibing and Luo, Hao and Wang, Fan and others},
  journal = {arXiv preprint arXiv:2506.21539},
  year    = {2025}
}

@inproceedings{urdformer,
  title     = {{URDFormer}: A Pipeline for Constructing Articulated Simulation Environments from Real-World Images},
  author    = {Chen, Zoey and Walsman, Aaron and Memmel, Marius and Mo, Kaichun and Fang, Alex and Vemuri, Karthikeya and Wu, Alan and Fox, Dieter and Gupta, Abhishek},
  booktitle = {Robotics: Science and Systems (RSS)},
  year      = {2024},
  eprint    = {2405.11656},
  archivePrefix = {arXiv}
}

@inproceedings{physxanything,
  title     = {{PhysX-Anything}: Simulation-Ready Physical 3D Assets from Single Image},
  author    = {Cao, Ziang and Hong, Fangzhou and Chen, Zhaoxi and Pan, Liang and Liu, Ziwei},
  booktitle = {IEEE/CVF Conference on Computer Vision and Pattern Recognition (CVPR)},
  year      = {2026},
  eprint    = {2511.13648},
  archivePrefix = {arXiv}
}

@misc{gam,
  title   = {Geometric Action Model for Robot Policy Learning},
  author  = {Han, Jisang and Jeon, Seonghu and Jung, Jaewoo and Zurbr\"{u}gg, Ren\'{e} and An, Honggyu and Portela, Tifanny and Hutter, Marco and Pollefeys, Marc and Kim, Seungryong and Hong, Sunghwan},
  year    = {2026},
  eprint  = {2606.17046},
  archivePrefix = {arXiv}
}

@inproceedings{dexart,
  title     = {{DexArt}: Benchmarking Generalizable Dexterous Manipulation with Articulated Objects},
  author    = {Bao, Chen and Xu, Helin and Qin, Yuzhe and Wang, Xiaolong},
  booktitle = {IEEE/CVF Conference on Computer Vision and Pattern Recognition (CVPR)},
  year      = {2023}
}

@inproceedings{articubot,
  title     = {{ArticuBot}: Learning Universal Articulated Object Manipulation Policy via Large Scale Simulation},
  author    = {Wang, Yufei and Wang, Ziyu and Nakura, Mino and Bhowal, Pratik and Kuo, Chia-Liang and Chen, Yi-Ting and Erickson, Zackory and Held, David},
  booktitle = {Robotics: Science and Systems (RSS)},
  year      = {2025},
  eprint    = {2503.03045},
  archivePrefix = {arXiv},
  primaryClass  = {cs.RO}
}

@misc{artibench,
  title   = {{ArtiBench} and {ArtiBrain}: Benchmarking Generalizable Vision-Language Articulated Object Manipulation},
  author  = {Wu, Yuhan and Wei, Tiantian and Wang, Shuo and Wang, ZhiChao and Zhang, Yanyong and Cremers, Daniel and Xia, Yan},
  year    = {2025},
  eprint  = {2511.20330},
  archivePrefix = {arXiv}
}

@inproceedings{rtx,
  title     = {Open X-Embodiment: Robotic Learning Datasets and RT-X Models},
  author    = {O'Neill, Abby and Rehman, Abdul and Maddukuri, Abhiram and Gupta, Abhishek and Padalkar, Abhishek and Lee, Abraham and Pooley, Acorn and Gupta, Agrim and Mandlekar, Ajay and Jain, Ajinkya and others},
  booktitle = {IEEE International Conference on Robotics and Automation (ICRA)},
  pages     = {6892--6903},
  year      = {2024},
  organization = {IEEE}
}

@inproceedings{octo,
  title     = {{Octo}: An Open-Source Generalist Robot Policy},
  author    = {{Octo Model Team} and Ghosh, Dibya and Walke, Homer and Pertsch, Karl and Black, Kevin and Mees, Oier and Dasari, Sudeep and Hejna, Joey and Kreiman, Tobias and Xu, Charles and Luo, Jianlan and Tan, You Liang and Chen, Lawrence Yunliang and Sanketi, Pannag and Vuong, Quan and Xiao, Ted and Sadigh, Dorsa and Finn, Chelsea and Levine, Sergey},
  booktitle = {Robotics: Science and Systems (RSS)},
  year      = {2024},
  doi       = {10.15607/RSS.2024.XX.090},
  eprint    = {2405.12213},
  archivePrefix = {arXiv},
  primaryClass  = {cs.RO}
}

@inproceedings{spatialvla,
  title     = {{SpatialVLA}: Exploring Spatial Representations for Visual-Language-Action Model},
  author    = {Qu, Delin and Song, Haoming and Chen, Qizhi and Yao, Yuanqi and Ye, Xinyi and Ding, Yan and Wang, Zhigang and Gu, JiaYuan and Zhao, Bin and Wang, Dong and Li, Xuelong},
  booktitle = {Robotics: Science and Systems (RSS)},
  year      = {2025},
  eprint    = {2501.15830},
  archivePrefix = {arXiv},
  primaryClass  = {cs.RO}
}

@article{evo0,
  title   = {{Evo-0}: Vision-Language-Action Model with Implicit Spatial Understanding},
  author  = {Lin, Tao and Li, Gen and Zhong, Yilei and Zou, Yanwen and Zhao, Bo},
  journal = {arXiv preprint arXiv:2507.00416},
  year    = {2025}
}

@inproceedings{depthvla,
  title     = {{DepthVLA}: Enhancing Vision-Language-Action Models with Depth-Aware Spatial Reasoning},
  author    = {Yuan, Tianyuan and Liu, Yicheng and Lu, Chenhao and Chen, Zhuoguang and Jiang, Tao and Zhao, Hang},
  booktitle = {IEEE International Conference on Robotics and Automation (ICRA)},
  year      = {2026},
  eprint    = {2510.13375},
  archivePrefix = {arXiv}
}

@misc{jepavla,
  title   = {{JEPA-VLA}: Video Predictive Embedding is Needed for VLA Models},
  author  = {Miao, Shangchen and Feng, Ningya and Wu, Jialong and Lin, Ye and He, Xu and Li, Dong and Long, Mingsheng},
  year    = {2026},
  eprint  = {2602.11832},
  archivePrefix = {arXiv}
}

@inproceedings{part2gs,
  title     = {{Part\textsuperscript{2}GS}: Part-aware Modeling of Articulated Objects using 3D Gaussian Splatting},
  author    = {Yu, Tianjiao and Shah, Vedant and Wahed, Muntasir and Shen, Ying and Nguyen, Kiet A. and Lourentzou, Ismini},
  booktitle = {IEEE/CVF Conference on Computer Vision and Pattern Recognition (CVPR)},
  pages     = {18913--18923},
  year      = {2026}
}

@inproceedings{momasg,
  title     = {Articulated 3D Scene Graphs for Open-World Mobile Manipulation},
  author    = {B{\"u}chner, Martin and R{\"o}fer, Adrian and Engelbracht, Tim and Welschehold, Tim and Bauer, Zuria and Blum, Hermann and Pollefeys, Marc and Valada, Abhinav},
  booktitle = {Conference on Robot Learning (CoRL)},
  year      = {2026},
  eprint    = {2602.16356},
  archivePrefix = {arXiv}
}

@article{forcetwin,
  title     = {{ForceTwin}: Physics-informed Digital Twins for Robotic Manipulation from Instrumented Human Interaction},
  author    = {Engelbracht, Tim and Zurbr{\"u}gg, Ren{\'e} and Mittal, Mayank and Hutter, Marco and Pollefeys, Marc and Blum, Hermann and Bauer, Zuria},
  journal   = {arXiv preprint arXiv:2609.21751},
  year      = {2026}
}

@inproceedings{dream2flow,
  title     = {{Dream2Flow}: Bridging Video Generation and Open-World Manipulation with 3D Object Flow},
  author    = {Dharmarajan, Karthik and Huang, Wenlong and Wu, Jiajun and Fei-Fei, Li and Zhang, Ruohan},
  booktitle = {IEEE International Conference on Robotics and Automation (ICRA)},
  year      = {2026},
  eprint    = {2512.24766},
  archivePrefix = {arXiv}
}

@inproceedings{vitacman,
  title     = {{Vi-TacMan}: Articulated Object Manipulation via Vision and Touch},
  author    = {Cui, Leiyao and Zhao, Zihang and Xie, Sirui and Zhang, Wenhuan and Han, Zhi and Zhu, Yixin},
  booktitle = {IEEE International Conference on Robotics and Automation (ICRA)},
  year      = {2026}
}

@inproceedings{wei2022chain,
  title     = {Chain-of-Thought Prompting Elicits Reasoning in Large Language Models},
  author    = {Wei, Jason and Wang, Xuezhi and Schuurmans, Dale and Bosma, Maarten and Ichter, Brian and Xia, Fei and Chi, Ed H. and Le, Quoc V. and Zhou, Denny},
  booktitle = {Advances in Neural Information Processing Systems (NeurIPS)},
  year      = {2022}
}

@misc{cadene2024lerobot,
  author       = {Cadene, R{\'e}mi and Alibert, Simon and Soare, Alexander and Gallouedec, Quentin and Zouitine, Adil and Palma, Steven and Kooijmans, Pepijn and Aractingi, Michel and Shukor, Mustafa and Aubakirova, Dana and Russi, Martino and Capuano, Francesco and Pascal, Caroline and Choghari, Jade and Meftah, Khalil and Ellerbach, Maxime and Moss, Jess and Wolf, Thomas},
  title        = {{LeRobot}: State-of-the-art Machine Learning for Real-World Robotics in {PyTorch}},
  year         = {2024}
}

@inproceedings{upvla,
  title = {{UP-VLA}: A Unified Understanding and Prediction Model for Embodied Agent},
  author = {Zhang, Jianke and Guo, Yanjiang and Hu, Yucheng and Chen, Xiaoyu and Zhu, Xiang and Chen, Jianyu},
  booktitle = {Proceedings of the 42nd International Conference on Machine Learning (ICML)},
  pages = {74911--74922},
  year = {2025},
  volume = {267},
  series = {Proceedings of Machine Learning Research},
  publisher = {PMLR},
  url = {https://proceedings.mlr.press/v267/zhang25w.html}
}

@inproceedings{gr1,
  title = {Unleashing Large-Scale Video Generative Pre-training for Visual Robot Manipulation},
  author = {Wu, Hongtao and Jing, Ya and Cheang, Chilam and Chen, Guangzeng and Xu, Jiafeng and Li, Xinghang and Liu, Minghuan and Li, Hang and Kong, Tao},
  booktitle = {International Conference on Learning Representations (ICLR)},
  year = {2024}
}

@inproceedings{smolvlm,
  title = {{SmolVLM}: Redefining Small and Efficient Multimodal Models},
  author = {Marafioti, Andi and Zohar, Orr and Farr{\'e}, Miquel and Noyan, Merve and Bakouch, Elie and Jim{\'e}nez, Pedro and Zakka, Cyril and Ben Allal, Loubna and Lozhkov, Anton and Tazi, Nouamane and Srivastav, Vaibhav and Lochner, Joshua and Larcher, Hugo and Morlon, Mathieu and Tunstall, Lewis and von Werra, Leandro and Wolf, Thomas},
  booktitle = {Conference on Language Modeling (COLM)},
  year = {2025}
}

@inproceedings{showo,
  title = {{Show-o}: One Single Transformer to Unify Multimodal Understanding and Generation},
  author = {Xie, Jinheng and Mao, Weijia and Bai, Zechen and Zhang, David Junhao and Wang, Weihao and Lin, Kevin Qinghong and Gu, Yuchao and Chen, Zhijie and Yang, Zhenheng and Shou, Mike Zheng},
  booktitle = {International Conference on Learning Representations (ICLR)},
  year = {2025}
}
}

\clearpage
\appendix
\section*{Appendix}
\section{Notation}

\label{app:geometry}

\Cref{tab:method-names} summarizes the method notation. The indices $i$, $t$, $j$, and $k$ denote the camera view, time step, visual token, and geometry-query index, respectively; $(i,j)$ identifies token $j$ in view $i$.

\tablefirsthead{\toprule Symbol & Definition \\\midrule}

\tablehead{\toprule Symbol & Definition \\\midrule}

\tabletail{\midrule}

\tablelasttail{\bottomrule}

\makeatletter\@ifundefined{nolinenumbers}{}{\nolinenumbers}\makeatother
\begingroup
\captionof{table}{Method notation, ordered alphabetically by symbol.}
\label{tab:method-names}
\endgroup
{\footnotesize\setlength{\tabcolsep}{2pt}%
\begin{supertabular}{@{}>{\centering\arraybackslash}p{0.40\linewidth}p{0.56\linewidth}@{}}

$A_{t:t+H}$ & action chunk \\

$\hat{A}_{\tau}$ & action predicted at step $\tau$ \\

$b$ & a point on the hinge axis \\

$c(\varphi)$ & multi-frequency trigonometric embedding \\

${d}_i,\,{c}_i$ & ray direction and camera center of view $i$ \\

$\delta$ & signed prismatic displacement \\

$D$ & hidden dimension of the backbone Transformer \\

$E$ & word-embedding table \\

$E'$ & word-embedding table compressed by $W_{\mathrm{c}}$ \\

$f_k$ & object-level motion token of the separated representation, query $k$ \\

$F_t$ & dynamic geometric flow \\

$h$ & unit hinge axis; positive rotation opens \\

$H$ & number of future action steps \\

$i$ & view index \\

$j$ & visual-token index \\

$K$ & number of geometry queries \\

$\ell$ & language instruction \\

$L$ & number of Transformer layers \\

$m_k$ & Commanded Motion Direction, $m_k=\sigma o(\varphi_k)$ \\

$\hat{M}_{\mathrm{obj},i}$, $\hat{M}_{\mathrm{mov},i}$, $\hat{M}_{\mathrm{hold},i}$ & predicted object, movable-part, and holdable-part masks in view $i$ \\

$N_i$ & number of visual tokens in view $i$ \\

$o,\,r$ & Opening Direction and Radial Direction \\

$O_t$ & multi-view observation \\

$p_\theta$ & policy \\

$p_{i,j}$ & Articulation Plan token of the $j$-th token in view $i$ \\

$\varphi$ & unified angular-offset query \\

$\varphi_k=\sigma\theta_k$ & signed angular offsets \\

$P_t=(S_t,F_t)$ & articulation plan \\

$Q_h(\varphi)$ & rotation about $h$ by $\varphi$ \\

$\rho$ & perpendicular distance from a point to the hinge axis \\

$R_i$ & camera-to-world rotation of view $i$ \\

$s_t$ & proprioceptive state \\

$s_{i,j}$ & structured articulation representation of the $j$-th token in view $i$ \\

$\operatorname{sg}$ & stop-gradient \\

$\sigma$ & commanded motion sign, $\sigma\in\{+1,-1\}$ \\

$\sigma^{*},\,\hat{\sigma}$ & ground-truth sign and predicted sign \\

$S_t$ & structured articulation representation \\

$t$ & time step of the current observation \\

$\theta_k$ & non-negative angular offsets, $\theta_0=0$ \\

$U_i$ & Pl\"ucker camera embedding $[{d}_i;{c}_i\times{d}_i]$ \\

$\mathcal{V}$ & set of views \\

$y$ & discrete joint and handle types \\

$y_{\mathrm{joint}},y_{\mathrm{handle}}$ & object-level joint and handle types \\

$Z_i^{(L-1)}$ & visual features of view $i$ at the last layer \\

\end{supertabular}}
\par
\makeatletter\@ifundefined{linenumbers}{}{\linenumbers}\makeatother

\section{Dataset Construction and Statistics}

\label{app:dataset}

We curate two sources of robot-manipulation trajectories, partition them into training and evaluation subsets, and annotate each frame with an articulation representation.

\subsection{RoboCasa365-4arti}

\label{app:data-robocasa}

\subsubsection{Dataset Composition}

We select four human-demonstration tasks from RoboCasa365~\cite{robocasa365}: opening and closing a microwave, oven door, toaster-oven door, and fridge drawer. Each episode contains one single-DoF articulated object. Each task comprises 100 episodes, evenly divided between opening and closing, with a mean length of 174 frames (8.7\,s). The scenes vary in kitchen layout and style, including object appearance and background.

Data are collected using a 7-DoF Panda-Omron mounted on a mobile base with fixed height and negligible planar displacement. Three camera views (left, right, and wrist) are recorded at 20\,Hz. The training and evaluation partitions are defined in \cref{app:robocasa}.

\subsubsection{Dataset Splits}

\label{app:robocasa}

Each human-demonstration episode is assigned to one of three partitions: Seen, Layout-OOD, or Style-OOD (\cref{tab:robocasa-splits}). Training uses the Seen episodes. Seen evaluation replays these episodes after adding noise to the arm's initial joint configuration (variance $0.02$). Layout-OOD contains no layout identifiers observed in Seen. Style-OOD contains no style identifiers observed in Seen. Unseen evaluation is the union of Layout-OOD and Style-OOD. Opening and closing episodes are partitioned separately, with 50 episodes per direction for each task.

\begin{table*}[t]

\centering
\caption{RoboCasa365-4arti episode partition. Each pair is $(\mathrm{layout\ id},\mathrm{style\ id})$. Open and close are episode counts. The last column lists unique scene pairs with no repetition within or across partitions; one pair may correspond to multiple episodes. Unseen evaluation is the union of Layout-OOD and Style-OOD.}

\label{tab:robocasa-splits}

\scriptsize

\setlength{\tabcolsep}{3pt}

\begin{tabular}{@{}llrr p{0.62\textwidth}@{}}

\toprule

Task & Set & Open & Close & (Layout id, style id) \\

\midrule

Microwave & Seen & 35 & 32 & (12, 53), (13, 45), (13, 56), (14, 28), (14, 46), (15, 16), (15, 21), (15, 56), (16, 35), (16, 60), (18, 33), (18, 55), (19, 15), (19, 38), (19, 41), (23, 22), (24, 25), (26, 39), (26, 53), (29, 21), (30, 25), (30, 56), (32, 22), (32, 39), (33, 13), (35, 21), (35, 35), (37, 16), (37, 32), (39, 29), (39, 41), (39, 50), (40, 35), (42, 27), (42, 53), (42, 55), (42, 56), (43, 22), (43, 29), (44, 54), (45, 11), (45, 23), (45, 33), (46, 11), (46, 32), (47, 17), (48, 35), (48, 60), (49, 35), (49, 54), (51, 55), (51, 57), (53, 28), (54, 16), (55, 54), (55, 59), (56, 41), (56, 55), (58, 55), (60, 27), (60, 53) \\

Microwave & Layout-OOD & 8 & 9 & (11, 43), (20, 15), (20, 35), (25, 58), (25, 59), (25, 60), (27, 41), (31, 40), (34, 45), (36, 12), (38, 39), (41, 12), (41, 16), (41, 53), (50, 39), (52, 21), (57, 27) \\

Microwave & Style-OOD & 7 & 9 & (13, 30), (14, 48), (19, 48), (23, 20), (23, 34), (30, 20), (30, 47), (32, 58), (36, 20), (40, 34), (41, 49), (45, 30), (46, 31), (50, 42), (55, 42) \\

Oven door & Seen & 35 & 32 & (12, 11), (12, 17), (12, 22), (12, 36), (12, 43), (12, 47), (12, 50), (12, 55), (15, 11), (15, 17), (15, 20), (15, 22), (15, 28), (15, 37), (15, 41), (15, 43), (15, 44), (15, 59), (29, 19), (29, 33), (29, 38), (29, 39), (29, 42), (29, 43), (29, 48), (29, 51), (29, 56), (31, 17), (31, 28), (31, 33), (31, 36), (31, 37), (31, 45), (31, 50), (31, 51), (31, 56), (34, 19), (34, 20), (34, 21), (34, 33), (34, 42), (34, 44), (34, 47), (34, 59), (35, 27), (35, 39), (35, 43), (35, 44), (35, 49), (35, 55), (35, 56), (37, 12), (37, 15), (37, 19), (37, 21), (37, 22), (37, 38), (37, 39), (37, 41), (37, 43) \\

Oven door & Layout-OOD & 7 & 10 & (17, 22), (17, 24), (17, 34), (17, 40), (17, 56), (18, 49), (18, 55), (18, 59), (39, 27), (39, 36), (39, 40), (39, 60), (42, 21), (42, 32), (42, 43), (42, 45), (42, 48) \\

Oven door & Style-OOD & 8 & 8 & (12, 25), (12, 29), (15, 30), (15, 46), (17, 25), (17, 29), (18, 18), (18, 26), (18, 53), (18, 57), (29, 18), (35, 58), (42, 29), (42, 46) \\

Toaster-oven door & Seen & 30 & 35 & (12, 18), (12, 51), (15, 16), (15, 29), (15, 33), (16, 46), (17, 31), (17, 41), (17, 51), (17, 55), (17, 58), (22, 43), (23, 30), (25, 18), (25, 27), (25, 29), (25, 38), (25, 41), (26, 13), (26, 19), (26, 24), (28, 11), (28, 42), (28, 47), (29, 21), (29, 43), (29, 50), (30, 27), (32, 12), (35, 14), (35, 25), (35, 43), (35, 59), (39, 21), (39, 34), (39, 45), (39, 59), (40, 22), (40, 38), (41, 12), (41, 31), (41, 48), (41, 55), (41, 59), (43, 16), (43, 25), (43, 36), (43, 43), (43, 46), (44, 34), (44, 47), (45, 13), (45, 46), (45, 48), (45, 59), (46, 14), (46, 29), (52, 33), (52, 52), (55, 38), (58, 53), (59, 11), (59, 19), (59, 22) \\

Toaster-oven door & Layout-OOD & 14 & 8 & (13, 27), (14, 31), (18, 51), (18, 52), (21, 25), (21, 45), (27, 30), (33, 58), (36, 13), (37, 24), (38, 34), (42, 36), (42, 42), (48, 50), (49, 36), (50, 58), (53, 53), (56, 36), (60, 12), (60, 13), (60, 31), (60, 58) \\

Toaster-oven door & Style-OOD & 6 & 7 & (13, 28), (19, 57), (23, 40), (24, 32), (26, 15), (39, 17), (45, 23), (49, 60), (51, 35), (51, 37), (52, 49), (53, 39), (60, 56) \\

Fridge drawer & Seen & 30 & 35 & (12, 11), (12, 30), (12, 41), (12, 49), (12, 57), (13, 14), (13, 22), (13, 42), (15, 30), (15, 34), (17, 11), (23, 11), (23, 15), (23, 17), (27, 20), (27, 31), (27, 57), (28, 20), (28, 39), (28, 49), (28, 53), (30, 36), (30, 53), (31, 13), (31, 33), (31, 60), (33, 18), (33, 33), (33, 43), (34, 12), (34, 58), (35, 12), (35, 20), (35, 36), (35, 55), (39, 26), (39, 42), (39, 43), (39, 55), (39, 60), (42, 18), (44, 36), (47, 12), (48, 13), (48, 18), (49, 21), (49, 22), (49, 42), (50, 26), (50, 42), (51, 49), (55, 15), (55, 41), (55, 54), (58, 18), (58, 54), (60, 14), (60, 26), (60, 30), (60, 33), (60, 55) \\

Fridge drawer & Layout-OOD & 12 & 7 & (11, 39), (11, 41), (16, 34), (19, 39), (20, 11), (20, 39), (37, 15), (40, 20), (46, 11), (46, 55), (52, 17), (52, 22), (53, 14), (53, 15), (54, 55), (54, 58), (56, 18), (56, 26), (56, 55) \\

Fridge drawer & Style-OOD & 8 & 8 & (12, 46), (26, 52), (27, 29), (33, 19), (34, 51), (35, 29), (42, 19), (42, 45), (45, 16), (49, 16), (51, 45), (53, 50), (54, 48), (55, 32), (58, 59), (59, 16) \\

\bottomrule

\end{tabular}

\end{table*}

\subsection{PartNet-Mani}

\label{app:data-partnet}

\subsubsection{Automated Trajectory Construction}

\label{app:pipeline}

We construct PartNet-Mani from PartNet-Mobility~\cite{partnetmobility} to expand articulated-object diversity. PartNet-Mani contains 30 objects, scaled to a height of 0.60\,m: 22 storage-furniture items, 7 tables, and a trash can. The released split comprises 614 episodes recorded at 20\,Hz, with a mean length of 236 frames (11.8\,s). We use a fixed-base 7-DoF Panda with its arm base 0.05\,m above the ground. Object categories, joint and handle types, and Seen/Unseen episode counts are reported in \cref{app:objects}.

Following RoboCasa and RoboCasa365~\cite{robocasa,robocasa365}, we record three views (left, right, and wrist). URDF models are converted to MJCF for trajectory planning with PyRoki~\cite{pyroki} and simulation replay in MuJoCo~\cite{mujoco}, while preserving their visual and collision geometries.

Each episode comprises four stages: \textit{Approach}, which moves the gripper to a 40\,mm hover pose; \textit{Transit}, which advances to the grasp depth; \textit{Grasp}, which follows the joint motion while maintaining contact; and \textit{Retreat}, which withdraws along the direction opposite to the fingers.

The statistics of both collections are reported in \cref{tab:app-data-stats}.

\begin{figure}[t]

\centering

{\footnotesize (a) PartNet-Mobility trash can 11279}\\[1pt]

\includegraphics[width=\linewidth]{fig/pipeline_11279__joint_0.pdf}\\[3pt]

{\footnotesize (b) PartNet-Mobility table 19855}\\[1pt]

\includegraphics[width=\linewidth]{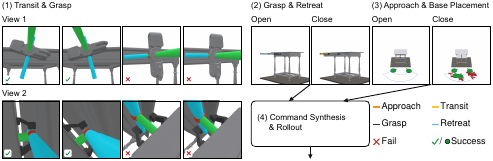}

\caption{(a) PartNet-Mobility~\cite{partnetmobility} trash can 11279; (b) table 19855. The two objects have distinct geometries. Each strip shows, from left to right, transit and grasp, grasp and retreat, approach and base placement, and command synthesis. Successful grasps are retained and failed grasps are rejected. The cyan axis is the handle principal axis $\mathbf{a}_{\mathrm{handle}}$, the green axis is the outward panel normal $\mathbf{a}_{\mathrm{panel}}$, and the red point is the target midpoint $\mathbf{x}_{\mathrm{target}}$. The overhead view shows the base-sampling ring (radius $0.45$--$0.85$\,m; azimuth $-60^\circ$ to $60^\circ$), with the selected placement highlighted. For closing, the ring is recentered at the handle of the opened object. The resulting commands are replayed in simulation.}

\label{fig:app-partnet-pipeline}

\end{figure}

\begin{table}[ht]

\centering
\caption{Mean episode length in frames, rounded to the nearest frame.}

\label{tab:app-data-stats}

\resizebox{\columnwidth}{!}{%

\begin{tabular}{lrrrr}

\toprule

Collection & Categories & Objects & Total frames & Mean frames \\

\midrule

RoboCasa365-4arti & 4 & 50 & 69798 & 174 \\

PartNet-Mani & 3 & 30 & 144719 & 236 \\

\bottomrule

\end{tabular}}

\end{table}
\Cref{fig:app-partnet-pipeline} illustrates the construction pipeline for two objects. The procedure is shared across objects, while their geometries differ.

\textbf{Gripper Pose Parameterization.} The gripper pose is parameterized before base placement and inverse-kinematics (IK) solving. We define three geometric quantities from the object surface: (i) the handle principal axis $\mathbf{a}_{\mathrm{handle}}$, annotated as the cyan axis in \cref{fig:app-partnet-pipeline}, estimated by PCA in the panel plane after removing its component along the approach direction; (ii) the outward normal $\mathbf{a}_{\mathrm{panel}}$ of the movable panel through the handle center, annotated as the green axis in \cref{fig:app-partnet-pipeline}; and (iii) the target midpoint $\mathbf{x}_{\mathrm{target}}$ between the finger pads on the $\mathbf{a}_{\mathrm{panel}}$ axis, annotated as the red point in \cref{fig:app-partnet-pipeline}. The displacement of $\mathbf{x}_{\mathrm{target}}$ from the panel defines the insertion depth.

The finger direction is opposite to $\mathbf{a}_{\mathrm{panel}}$, so the jaw plane is perpendicular to that axis. The finger-opening direction is perpendicular to $\mathbf{a}_{\mathrm{handle}}$, placing the line between the finger pads orthogonal to the handle's long axis. For bar handles, the gripper is tilted about $\mathbf{a}_{\mathrm{handle}}$; for knobs, $\mathbf{a}_{\mathrm{handle}}$ is rotated about $\mathbf{a}_{\mathrm{panel}}$. The gripper orientation follows these axes, with tilt angles sampled from $-90^\circ$ to $90^\circ$ in $5^\circ$ increments.

Transit begins 40\,mm from the panel and proceeds along the finger direction toward the red target point. Insertion depth is sampled from $0$ to $40\,mm$ in $5\,mm$ increments. A candidate is rejected if the open-hand hover, insertion motion, or finger closure contacts the ground; if the palm collides with the handle or panel; or if the closed fingers fail to capture the handle.

\textbf{Grasp and Retreat Trajectories.} The MJCF joint motion provides the handle trajectory as privileged information. We weld the grasp pose to the movable link and propagate it along this trajectory. Transit is performed at the initial task configuration: the panel is closed for opening tasks and open for closing tasks. During Grasp, the hand follows the joint motion. Revolute joints traverse $80^\circ$ from the closed configuration; closing tasks follow the same range in reverse. Prismatic joints traverse their full stroke. At the terminal pose, the hand retreats opposite to its current finger direction by a distance sampled once from 0.05\,m to 0.10\,m in 5\,mm intervals.

\textbf{Base Placement and Approach.} Fixed-base placements are sampled on a ring centered at the handle's ground projection, with radii from 0.45\,m to 0.85\,m and azimuths from $-60^\circ$ to $60^\circ$. We sample 24 base placements randomly, each 0.05\,m above the floor and oriented toward the panel. For each placement, multiple initial arm configurations are generated by adding 0.02\,rad Gaussian noise to each joint of the home posture.

The Approach segment connects each initial arm configuration to the 40\,mm hover pose. We concatenate it with the Transit, Grasp, and Retreat trajectories and resample the complete path at 5\,mm intervals.

IK is solved independently at each waypoint, with target tolerances of approximately 0.1\,mm and $0.1^\circ$. A path is rejected if any waypoint lacks an IK solution. The resulting joint configurations are then checked for robot self-collision and robot--object collision; paths containing collisions are discarded.

For opening tasks, the base-sampling ring is centered on the handle in the closed configuration. For closing, when successful opening trajectories are available, we evaluate three base-placement sets: (i) a new ring centered on the handle in the opened configuration; (ii) the successful opening bases, with arm configurations initialized from the noised home posture; and (iii) the same bases, with arm configurations initialized from the joint state at the end of the opening retreat and perturbed by noise.

\textbf{Joint-Space Trajectory Optimization.} Pointwise IK can produce substantial joint-space discontinuities despite small end-effector displacements. We therefore use PyRoki~\cite{pyroki} to optimize the complete joint-angle sequence with the base fixed. The end-effector pose is enforced as an equality constraint during Grasp and as a soft tracking objective in the other stages. Joint limits and collision clearance are included in the optimization.

Pose-tracking weights are stage-dependent. Approach, from the sampled initial arm configuration to the 40\,mm hover pose, uses position and orientation weights of $20/4$; Transit and Retreat use $50/10$. During Grasp, the pose constraint is enforced as an equality. The first difference between adjacent joint waypoints is weighted by $0.01$. The second difference along the waypoint index is estimated with the five-point stencil $(-q_{t+2}+16q_{t+1}-30q_t+16q_{t-1}-q_{t-2})/12$ and weighted by $10^{-4}$. Self-collision and world-collision terms use weights of $5$ and $10$, respectively, with margins of $0.02$\,m and $0.05$\,m.

We measure the second difference of each arm joint before and after joint-space trajectory optimization (\cref{tab:step4-second-diff}), $|\Delta^{2}q|=|\Delta q_{t+1}-\Delta q_t|=|q_{t+2}-2q_{t+1}+q_t|$, in rad/waypoint$^{2}$. Under uniform waypoint spacing, this quantity is proportional to angular acceleration. The seven rows are the revolute joints in \texttt{panda\_arm\_hand.urdf}, in URDF order: $j0$ denotes \texttt{panda\_joint1} (\texttt{panda\_link0}--\texttt{panda\_link1}), and $j6$ denotes \texttt{panda\_joint7} (\texttt{panda\_link6}--\texttt{panda\_link7}). The released PartNet-Mani set contains 614 episodes. This comparison uses the trajectories for which joint sequences are available both before and after optimization. The largest reductions occur for $j0$ and $j2$ (\texttt{panda\_joint1} and \texttt{panda\_joint3}): their mean second differences decrease to $71.1\%$ and $70.3\%$ of the respective pre-optimization values, and their variances decrease to $76.5\%$ and $73.1\%$, respectively. The reductions for $j4$ (\texttt{panda\_joint5}) are smaller. The means for $j1$, $j3$, and $j6$ increase by about $6.3\%$, $7.6\%$, and $4.9\%$, respectively, while the mean for $j5$ increases by $0.6\%$. The largest variance increase is for $j6$, reaching $1.25\times$ its pre-optimization value. Here, $j3$ denotes \texttt{panda\_joint4}, connecting \texttt{panda\_link3} and \texttt{panda\_link4}.

\begin{table}[!ht]
\centering
\caption{Per-joint second difference before and after joint-space trajectory optimization. $|\Delta^{2}q|$ is in rad/waypoint$^{2}$, evaluated on the same trajectories. Ratio is After divided by Before. Bold marks a decrease.}
\label{tab:step4-second-diff}

\resizebox{\columnwidth}{!}{%

\scriptsize

\setlength{\tabcolsep}{2pt}

\begin{tabular}{@{}lrrrrrr@{}}

\toprule

& \multicolumn{3}{c}{Mean $|\Delta^{2}q|$} & \multicolumn{3}{c}{Variance} \\

\cmidrule(lr){2-4} \cmidrule(lr){5-7}

Joint & Before & After & Ratio & Before & After & Ratio \\

\midrule

j0 & $2.273\times10^{-3}$ & $1.616\times10^{-3}$ & \textbf{0.711} & $5.43\times10^{-5}$ & $4.15\times10^{-5}$ & \textbf{0.765} \\

j1 & $7.98\times10^{-4}$ & $8.48\times10^{-4}$ & 1.063 & $1.01\times10^{-5}$ & $1.09\times10^{-5}$ & 1.083 \\

j2 & $2.318\times10^{-3}$ & $1.629\times10^{-3}$ & \textbf{0.703} & $5.50\times10^{-5}$ & $4.02\times10^{-5}$ & \textbf{0.731} \\

j3 & $9.07\times10^{-4}$ & $9.77\times10^{-4}$ & 1.076 & $1.10\times10^{-5}$ & $1.17\times10^{-5}$ & 1.061 \\

j4 & $1.293\times10^{-3}$ & $1.246\times10^{-3}$ & \textbf{0.964} & $3.40\times10^{-5}$ & $3.04\times10^{-5}$ & \textbf{0.892} \\

j5 & $9.70\times10^{-4}$ & $9.76\times10^{-4}$ & 1.006 & $1.12\times10^{-5}$ & $1.23\times10^{-5}$ & 1.102 \\

j6 & $9.89\times10^{-4}$ & $1.038\times10^{-3}$ & 1.049 & $1.43\times10^{-5}$ & $1.79\times10^{-5}$ & 1.250 \\

\bottomrule

\end{tabular}}
\end{table}

\textbf{Command Synthesis and Simulation Rollout.}
The optimized trajectory is converted into 20\,Hz action commands. Position and rotation increments are normalized by 50\,mm and 0.5\,rad, respectively, to $[-1,1]$. The gripper command is $+1$ for closed and $-1$ for open.

The target pose is generated according to the current execution stage. During Approach and Retreat, the position target advances along the path at approximately 150\,mm/s (7.5\,mm per command). During Transit and Grasp, a 5\,mm look-ahead is used, bounded by the corresponding grasp waypoint. The hover and initial grasp poses define the stage-transition conditions, which require position and orientation errors below 5\,mm and $5^\circ$, respectively. The gripper remains open during Approach and Transit, closes for 12 commands immediately before Grasp, and opens during Retreat.

For orientation control, let $R^{\star}$ denote the target orientation and $R$ the measured orientation before each command. The rotation increment is computed as $\Delta\omega=\log(R^{\star}R^{\top})$ and clipped to $\pm 0.5$\,rad. During Approach and Retreat, $R^{\star}$ is set to the orientation of the path point 7.5\,mm ahead, while during Transit it corresponds to the point 5\,mm ahead. Throughout the 12 closing commands, $R^{\star}$ remains fixed at the initial grasp orientation. During Grasp, the position target remains 5\,mm ahead, while $R^{\star}$ follows the orientation of the path point at the measured hand position.

Each action command is held for $1/20$\,s and simulated for 25 physics steps of $1/500$\,s using an operational-space torque controller with a proportional gain of 300 and a damping ratio of 1. The generated commands are replayed in simulation for validation. Episodes are discarded if the end-effector remains stationary for an extended period or if the object exhibits insufficient motion in the commanded direction. Floor, wall, and object textures are randomized during replay without modifying collision geometry or kinematics. Retained episodes are exported in the LeRobot format~\cite{cadene2024lerobot}.

\begin{table}[t]
\centering
\caption{Objects from PartNet-Mobility~\cite{partnetmobility} in PartNet-Mani. Open/Close and Seen/Unseen are episode counts.}
\label{tab:partnet-objects}

\scriptsize

\setlength{\tabcolsep}{1.5pt}

\resizebox{0.86\columnwidth}{!}{%

\begin{tabular}{@{}llcccc@{}}

\toprule

Category & Object id & Joint type & Handle type & Open/Close & Seen/Unseen \\

\midrule

Storage furniture & 41004 & Revolute & Bar & 10/10 & 14/6 \\

Storage furniture & 45176 & Revolute & Bar & 10/10 & 14/6 \\

Storage furniture & 45203 & Revolute & Bar & 10/10 & 14/6 \\

Storage furniture & 45212 & Revolute & Bar & 10/10 & 14/6 \\

Storage furniture & 45244 & Revolute & Bar & 10/11 & 15/6 \\

Storage furniture & 45248 & Prismatic & Bar & 10/11 & 15/6 \\

Storage furniture & 45267 & Revolute & Bar & 10/11 & 15/6 \\

Storage furniture & 45413 & Prismatic & Bar & 10/10 & 14/6 \\

Storage furniture & 45524 & Revolute & Bar & 10/11 & 15/6 \\

Storage furniture & 45606 & Revolute & Bar & 10/10 & 14/6 \\

Storage furniture & 45620 & Prismatic & Bar & 10/10 & 14/6 \\

Storage furniture & 45822 & Prismatic & Bar & 10/10 & 14/6 \\

Storage furniture & 45855 & Prismatic & Bar & 10/10 & 14/6 \\

Storage furniture & 45910 & Prismatic & Bar & 10/10 & 14/6 \\

Storage furniture & 45936 & Revolute & Bar & 10/10 & 14/6 \\

Storage furniture & 45950 & Revolute & Bar & 10/10 & 14/6 \\

Storage furniture & 46179 & Revolute & Bar & 10/10 & 14/6 \\

Storage furniture & 46197 & Revolute & Bar & 10/10 & 14/6 \\

Storage furniture & 46439 & Prismatic & Knob & 10/10 & 14/6 \\

Storage furniture & 46556 & Prismatic & Bar & 10/10 & 14/6 \\

Storage furniture & 47021 & Revolute & Bar & 10/10 & 14/6 \\

Storage furniture & 47168 & Prismatic & Bar & 10/10 & 14/6 \\

Table & 19855 & Prismatic & Knob & 10/12 & 15/7 \\

Table & 20411 & Prismatic & Knob & 10/10 & 14/6 \\

Table & 24644 & Prismatic & Knob & 10/12 & 15/7 \\

Table & 26503 & Prismatic & Knob & 10/11 & 15/6 \\

Table & 26806 & Prismatic & Knob & 10/11 & 15/6 \\

Table & 27044 & Prismatic & Bar & 10/11 & 15/6 \\

Table & 29525 & Prismatic & Bar & 10/11 & 15/6 \\

Trash can & 11279 & Revolute & Bar & 10/12 & 15/7 \\

\bottomrule

\end{tabular}}
\end{table}
\FloatBarrier

\subsubsection{Object-Level Statistics}

\label{app:objects}

PartNet-Mani contains 30 PartNet-Mobility objects~\cite{partnetmobility}: 22 storage-furniture items, 7 tables, and one trash can (\cref{tab:partnet-objects}). Joint and handle types follow the object catalog. Opening and closing episodes are counted separately. Seen and Unseen define an episode-level partition within each object, rather than a partition of the object set; every object contributes episodes to both subsets. Appearance seeds are disjoint between the subsets. The resulting split contains 431 Seen and 183 Unseen episodes (614 in total).

\definecolor{cvis}{HTML}{BDE9C5}
\definecolor{cins}{HTML}{A6E8E8}
\definecolor{cprop}{HTML}{B8ACDD}
\definecolor{cplan}{HTML}{A8C6E3}
\definecolor{cact}{HTML}{E7ECF2}
\newcommand{\tkplain}[2]{%
\begin{tabular}[t]{@{}c@{}}%
\fontsize{6.0}{6.5}\selectfont\bfseries\boldmath\strut #1\\[1.2pt]%
\fontsize{6.0}{6.5}\selectfont\mdseries #2%
\end{tabular}\hspace{1.8pt}}
\newcommand{\tk}[3]{%
\begin{tabular}[t]{@{}c@{}}%
\begingroup\setlength{\fboxsep}{0.6pt}\colorbox{#1}{\hspace{2.6mm}\fontsize{6.0}{6.5}\selectfont\bfseries\boldmath\strut #2\hspace{2.6mm}}\endgroup\\[1.2pt]%
\fontsize{6.0}{6.5}\selectfont\mdseries #3%
\end{tabular}\hspace{1.8pt}}

\begin{figure*}[t]
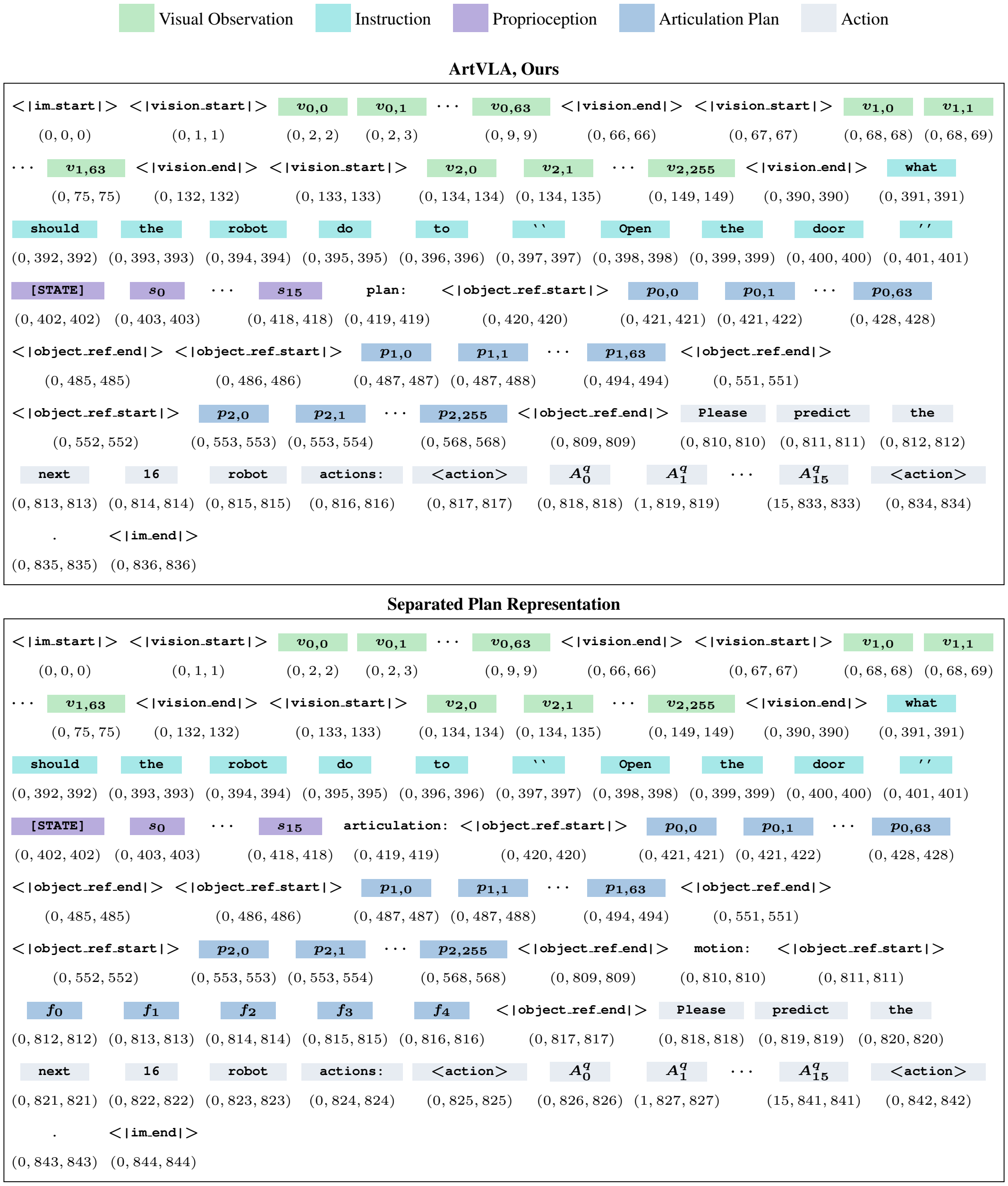

\centering
{\scriptsize
\colorbox{cvis}{\rule{0pt}{0.75em}\hspace{1.15em}}\ Visual Observation
\quad
\colorbox{cins}{\rule{0pt}{0.75em}\hspace{1.15em}}\ Instruction
\quad
\colorbox{cprop}{\rule{0pt}{0.75em}\hspace{1.15em}}\ Proprioception
\quad
\colorbox{cplan}{\rule{0pt}{0.75em}\hspace{1.15em}}\ Articulation Plan
\quad
\colorbox{cact}{\rule{0pt}{0.75em}\hspace{1.15em}}\ Action
\par}
\vspace{\baselineskip}
\setlength{\fboxsep}{3pt}%
\setlength{\fboxrule}{0.4pt}%
{\centering\scriptsize\textbf{ArtVLA, Ours}\par}
\vspace{0.1em}
\scalebox{0.9}{%
\fbox{\parbox{\dimexpr0.9\textwidth-2\fboxsep-2\fboxrule-4pt\relax}{\raggedright\setlength{\lineskip}{2pt}\setlength{\lineskiplimit}{2pt}
\tkplain{\texttt{\textless|im\_start|\textgreater}}{$(0,0,0)$}
\tkplain{\texttt{\textless|vision\_start|\textgreater}}{$(0,1,1)$}
\tk{cvis}{$v_{0,0}$}{$(0,2,2)$}
\tk{cvis}{$v_{0,1}$}{$(0,2,3)$}
\tkplain{$\cdots$}{}
\tk{cvis}{$v_{0,63}$}{$(0,9,9)$}
\tkplain{\texttt{\textless|vision\_end|\textgreater}}{$(0,66,66)$}
\tkplain{\texttt{\textless|vision\_start|\textgreater}}{$(0,67,67)$}
\tk{cvis}{$v_{1,0}$}{$(0,68,68)$}
\tk{cvis}{$v_{1,1}$}{$(0,68,69)$}
\tkplain{$\cdots$}{}
\tk{cvis}{$v_{1,63}$}{$(0,75,75)$}
\tkplain{\texttt{\textless|vision\_end|\textgreater}}{$(0,132,132)$}
\tkplain{\texttt{\textless|vision\_start|\textgreater}}{$(0,133,133)$}
\tk{cvis}{$v_{2,0}$}{$(0,134,134)$}
\tk{cvis}{$v_{2,1}$}{$(0,134,135)$}
\tkplain{$\cdots$}{}
\tk{cvis}{$v_{2,255}$}{$(0,149,149)$}
\tkplain{\texttt{\textless|vision\_end|\textgreater}}{$(0,390,390)$}
\tk{cins}{\texttt{what}}{$(0,391,391)$}
\tk{cins}{\texttt{should}}{$(0,392,392)$}
\tk{cins}{\texttt{the}}{$(0,393,393)$}
\tk{cins}{\texttt{robot}}{$(0,394,394)$}
\tk{cins}{\texttt{do}}{$(0,395,395)$}
\tk{cins}{\texttt{to}}{$(0,396,396)$}
\tk{cins}{\texttt{``}}{$(0,397,397)$}
\tk{cins}{\texttt{Open}}{$(0,398,398)$}
\tk{cins}{\texttt{the}}{$(0,399,399)$}
\tk{cins}{\texttt{door}}{$(0,400,400)$}
\tk{cins}{\texttt{''}}{$(0,401,401)$}
\tk{cprop}{\texttt{[STATE]}}{$(0,402,402)$}
\tk{cprop}{$s_{0}$}{$(0,403,403)$}
\tkplain{$\cdots$}{}
\tk{cprop}{$s_{15}$}{$(0,418,418)$}
\tkplain{\texttt{plan:}}{$(0,419,419)$}
\tkplain{\texttt{\textless|object\_ref\_start|\textgreater}}{$(0,420,420)$}
\tk{cplan}{$p_{0,0}$}{$(0,421,421)$}
\tk{cplan}{$p_{0,1}$}{$(0,421,422)$}
\tkplain{$\cdots$}{}
\tk{cplan}{$p_{0,63}$}{$(0,428,428)$}
\tkplain{\texttt{\textless|object\_ref\_end|\textgreater}}{$(0,485,485)$}
\tkplain{\texttt{\textless|object\_ref\_start|\textgreater}}{$(0,486,486)$}
\tk{cplan}{$p_{1,0}$}{$(0,487,487)$}
\tk{cplan}{$p_{1,1}$}{$(0,487,488)$}
\tkplain{$\cdots$}{}
\tk{cplan}{$p_{1,63}$}{$(0,494,494)$}
\tkplain{\texttt{\textless|object\_ref\_end|\textgreater}}{$(0,551,551)$}
\tkplain{\texttt{\textless|object\_ref\_start|\textgreater}}{$(0,552,552)$}
\tk{cplan}{$p_{2,0}$}{$(0,553,553)$}
\tk{cplan}{$p_{2,1}$}{$(0,553,554)$}
\tkplain{$\cdots$}{}
\tk{cplan}{$p_{2,255}$}{$(0,568,568)$}
\tkplain{\texttt{\textless|object\_ref\_end|\textgreater}}{$(0,809,809)$}
\tk{cact}{\texttt{Please}}{$(0,810,810)$}
\tk{cact}{\texttt{predict}}{$(0,811,811)$}
\tk{cact}{\texttt{the}}{$(0,812,812)$}
\tk{cact}{\texttt{next}}{$(0,813,813)$}
\tk{cact}{\texttt{16}}{$(0,814,814)$}
\tk{cact}{\texttt{robot}}{$(0,815,815)$}
\tk{cact}{\texttt{actions:}}{$(0,816,816)$}
\tk{cact}{\texttt{\textless action\textgreater}}{$(0,817,817)$}
\tk{cact}{$A_{0}^{q}$}{$(0,818,818)$}
\tk{cact}{$A_{1}^{q}$}{$(1,819,819)$}
\tkplain{$\cdots$}{}
\tk{cact}{$A_{15}^{q}$}{$(15,833,833)$}
\tk{cact}{\texttt{\textless action\textgreater}}{$(0,834,834)$}
\tkplain{\texttt{.}}{$(0,835,835)$}
\tkplain{\texttt{\textless|im\_end|\textgreater}}{$(0,836,836)$}
}}}
\par\vspace{0.4em}
{\centering\scriptsize\textbf{Separated Plan Representation}\par}
\vspace{0.1em}
\scalebox{0.9}{%
\fbox{\parbox{\dimexpr0.9\textwidth-2\fboxsep-2\fboxrule-4pt\relax}{\raggedright\setlength{\lineskip}{2pt}\setlength{\lineskiplimit}{2pt}
\tkplain{\texttt{\textless|im\_start|\textgreater}}{$(0,0,0)$}
\tkplain{\texttt{\textless|vision\_start|\textgreater}}{$(0,1,1)$}
\tk{cvis}{$v_{0,0}$}{$(0,2,2)$}
\tk{cvis}{$v_{0,1}$}{$(0,2,3)$}
\tkplain{$\cdots$}{}
\tk{cvis}{$v_{0,63}$}{$(0,9,9)$}
\tkplain{\texttt{\textless|vision\_end|\textgreater}}{$(0,66,66)$}
\tkplain{\texttt{\textless|vision\_start|\textgreater}}{$(0,67,67)$}
\tk{cvis}{$v_{1,0}$}{$(0,68,68)$}
\tk{cvis}{$v_{1,1}$}{$(0,68,69)$}
\tkplain{$\cdots$}{}
\tk{cvis}{$v_{1,63}$}{$(0,75,75)$}
\tkplain{\texttt{\textless|vision\_end|\textgreater}}{$(0,132,132)$}
\tkplain{\texttt{\textless|vision\_start|\textgreater}}{$(0,133,133)$}
\tk{cvis}{$v_{2,0}$}{$(0,134,134)$}
\tk{cvis}{$v_{2,1}$}{$(0,134,135)$}
\tkplain{$\cdots$}{}
\tk{cvis}{$v_{2,255}$}{$(0,149,149)$}
\tkplain{\texttt{\textless|vision\_end|\textgreater}}{$(0,390,390)$}
\tk{cins}{\texttt{what}}{$(0,391,391)$}
\tk{cins}{\texttt{should}}{$(0,392,392)$}
\tk{cins}{\texttt{the}}{$(0,393,393)$}
\tk{cins}{\texttt{robot}}{$(0,394,394)$}
\tk{cins}{\texttt{do}}{$(0,395,395)$}
\tk{cins}{\texttt{to}}{$(0,396,396)$}
\tk{cins}{\texttt{``}}{$(0,397,397)$}
\tk{cins}{\texttt{Open}}{$(0,398,398)$}
\tk{cins}{\texttt{the}}{$(0,399,399)$}
\tk{cins}{\texttt{door}}{$(0,400,400)$}
\tk{cins}{\texttt{''}}{$(0,401,401)$}
\tk{cprop}{\texttt{[STATE]}}{$(0,402,402)$}
\tk{cprop}{$s_{0}$}{$(0,403,403)$}
\tkplain{$\cdots$}{}
\tk{cprop}{$s_{15}$}{$(0,418,418)$}
\tkplain{\texttt{articulation:}}{$(0,419,419)$}
\tkplain{\texttt{\textless|object\_ref\_start|\textgreater}}{$(0,420,420)$}
\tk{cplan}{$p_{0,0}$}{$(0,421,421)$}
\tk{cplan}{$p_{0,1}$}{$(0,421,422)$}
\tkplain{$\cdots$}{}
\tk{cplan}{$p_{0,63}$}{$(0,428,428)$}
\tkplain{\texttt{\textless|object\_ref\_end|\textgreater}}{$(0,485,485)$}
\tkplain{\texttt{\textless|object\_ref\_start|\textgreater}}{$(0,486,486)$}
\tk{cplan}{$p_{1,0}$}{$(0,487,487)$}
\tk{cplan}{$p_{1,1}$}{$(0,487,488)$}
\tkplain{$\cdots$}{}
\tk{cplan}{$p_{1,63}$}{$(0,494,494)$}
\tkplain{\texttt{\textless|object\_ref\_end|\textgreater}}{$(0,551,551)$}
\tkplain{\texttt{\textless|object\_ref\_start|\textgreater}}{$(0,552,552)$}
\tk{cplan}{$p_{2,0}$}{$(0,553,553)$}
\tk{cplan}{$p_{2,1}$}{$(0,553,554)$}
\tkplain{$\cdots$}{}
\tk{cplan}{$p_{2,255}$}{$(0,568,568)$}
\tkplain{\texttt{\textless|object\_ref\_end|\textgreater}}{$(0,809,809)$}
\tkplain{\texttt{motion:}}{$(0,810,810)$}
\tkplain{\texttt{\textless|object\_ref\_start|\textgreater}}{$(0,811,811)$}
\tk{cplan}{$f_{0}$}{$(0,812,812)$}
\tk{cplan}{$f_{1}$}{$(0,813,813)$}
\tk{cplan}{$f_{2}$}{$(0,814,814)$}
\tk{cplan}{$f_{3}$}{$(0,815,815)$}
\tk{cplan}{$f_{4}$}{$(0,816,816)$}
\tkplain{\texttt{\textless|object\_ref\_end|\textgreater}}{$(0,817,817)$}
\tk{cact}{\texttt{Please}}{$(0,818,818)$}
\tk{cact}{\texttt{predict}}{$(0,819,819)$}
\tk{cact}{\texttt{the}}{$(0,820,820)$}
\tk{cact}{\texttt{next}}{$(0,821,821)$}
\tk{cact}{\texttt{16}}{$(0,822,822)$}
\tk{cact}{\texttt{robot}}{$(0,823,823)$}
\tk{cact}{\texttt{actions:}}{$(0,824,824)$}
\tk{cact}{\texttt{\textless action\textgreater}}{$(0,825,825)$}
\tk{cact}{$A_{0}^{q}$}{$(0,826,826)$}
\tk{cact}{$A_{1}^{q}$}{$(1,827,827)$}
\tkplain{$\cdots$}{}
\tk{cact}{$A_{15}^{q}$}{$(15,841,841)$}
\tk{cact}{\texttt{\textless action\textgreater}}{$(0,842,842)$}
\tkplain{\texttt{.}}{$(0,843,843)$}
\tkplain{\texttt{\textless|im\_end|\textgreater}}{$(0,844,844)$}
}}}
\caption{Serialized input representations and corresponding 3D RoPE coordinates $(t,h,w)$. Top: ArtVLA with token-level articulation plans. Bottom: the separated-plan variant evaluated in the ablation study, where five object-level geometric-flow tokens follow \texttt{motion:}. Token background colors indicate token types, while RoPE coordinates are shown below the corresponding tokens without shading.}
\label{fig:ctx}
\end{figure*}
\FloatBarrier

\section{Rollout Success Criteria}

\label{app:success}

Success is determined solely by normalized joint position (\cref{tab:success}); neither benchmark includes end-effector-pose, collision, or object-drop criteria. An episode succeeds if its threshold is met at any one time step. An opening episode succeeds when the joint position reaches the threshold, and a closing episode succeeds when the joint position reaches or falls below the threshold.

Reach is reported as the episode-averaged maximum normalized joint position for opening and minimum normalized joint position for closing. In PartNet-Mani, the object joint is held at its initial angle while the gripper command is non-positive; this initial hold is excluded from the success criterion.

\begin{table}[t]
\centering
\caption{Normalized joint-position thresholds for rollout success. An episode succeeds if its threshold is met at any one time step. On RoboCasa365-4arti the position is the joint's fraction of its own range. On PartNet-Mani, a revolute joint is measured from its closed limit over the $80^\circ$ demonstration travel, and a prismatic joint over its own range.}
\label{tab:success}
\footnotesize
\setlength{\tabcolsep}{3pt}
\begin{tabular}{@{}lcc@{}}
\toprule
Dataset & Opening Task & Closing Task \\
\midrule
\textbf{RoboCasa365-4arti} & & \\
\quad Microwave & $\ge 0.90$ & $\le 0.005$ \\
\quad Oven door & $\ge 0.90$ & $\le 0.05$ \\
\quad Toaster-oven door & $\ge 0.90$ & $\le 0.005$ \\
\quad Fridge drawer & $\ge 0.70$ & $\le 0.05$ \\
\midrule
\textbf{PartNet-Mani} & $\ge 0.95$ & $\le 0.005$ \\
\bottomrule
\end{tabular}
\end{table}

\section{Policy Context Serialization}

\label{app:prompt}

\Cref{fig:ctx} shows the serialized input formats of ArtVLA and of the separated-plan variant evaluated in the ablation study. Both formats follow our backbone (Qwen2.5-VL-3B)~\cite{qwen25vl}. Each token is displayed in bold above its corresponding 3D RoPE position ID triple $(t,h,w)$, representing the timestep and 2D token position. Indices start at $0$. For non-visual and non-articulation-plan tokens, $t=0$ and $h=w$, equal to the token index. Visual tokens and Articulation Plan tokens follow row-major grids anchored at the preceding delimiter. According to our experimental setting, with a visual-tower downsampling factor of $28$, the three input views have resolutions of $224\times224$, $224\times224$, and $448\times448$, yielding grid side lengths of $8$, $8$, and $16$, respectively. $A_{0}^{q},A_{1}^{q},\ldots,A_{15}^{q}$ are the input action queries. Action query $A_{h}^{q}$ uses time index $h$. Instruction words are shown as separate units for readability and do not represent the byte-pair encoding produced by the Qwen2.5-VL tokenizer. The \texttt{[STATE]} marker is followed by $s_0,\ldots,s_{15}$. Both action delimiters are the literal token string \texttt{\textless action\textgreater}.


\end{document}